%% file: main.tex
\documentclass{article}
\usepackage[T1]{fontenc}
\usepackage{float}
\usepackage{iclr2027_conference,times}
\usepackage{xurl}
\usepackage[hidelinks]{hyperref}
\usepackage{url}
\usepackage{graphicx}
\usepackage{booktabs,array,multirow,colortbl}
\usepackage{wrapfig}
\usepackage{amsmath,amssymb}
\input{prompt_styles}

\title{CueDuet: Distilling What to Say\\
and How to Speak for\\
Paralinguistic-Aware Spoken Dialogue}
\hypersetup{pdfauthor={Yun Hong, Yan Zhou, Yang Feng},
  pdftitle={CueDuet: Distilling What to Say and How to Speak for Paralinguistic-Aware Spoken Dialogue}}

\iclrfinalcopy
\author{Yun Hong$^{1,2,3}$, Yan Zhou$^{1,2,3}$, Yang Feng$^{1,2,3}$\thanks{Corresponding author.}\\
\begin{tabular}[t]{@{}r@{\hspace{0.25em}}l@{}}
$^{1}$ & Key Laboratory of Intelligent Information Processing,\\
       & Institute of Computing Technology, Chinese Academy of Sciences (ICT/CAS)\\
$^{2}$ & State Key Laboratory of AI Safety,\\
       & Institute of Computing Technology, Chinese Academy of Sciences\\
$^{3}$ & University of Chinese Academy of Sciences, Beijing, China\\
\multicolumn{2}{@{}l@{}}{\texttt{hongyun25s@ict.ac.cn, fengyang@ict.ac.cn}}
\end{tabular}}

\begin{document}
\maketitle
\lhead{Published as a conference paper at ICLR 2027}
\input{sections/abstract}
\input{sections/introduction}
\input{sections/related_work}
\input{sections/method}

\input{sections/experiments}
\input{sections/analysis}

\input{sections/conclusion}

\input{sections/ai_use_statement}
\input{sections/acknowledgments}

\begingroup
\interlinepenalty=10000

\input{main.bbl}
\endgroup
\clearpage
\appendix
\input{sections/appendix_data_construction}
\input{sections/appendix_evaluation}

\input{sections/appendix_training}
\input{sections/appendix_analysis}

\end{document}

%% file: prompt_styles.tex
\usepackage{tcolorbox}
\tcbuselibrary{skins,breakable}
\definecolor{PromptInk}{HTML}{263440}
\definecolor{PromptRule}{HTML}{ACB6C0}
\definecolor{PromptPaper}{HTML}{F7F8FA}
\definecolor{PromptTitle}{HTML}{E9EDF1}
\newtcolorbox{promptbox}[2][]{
  enhanced,breakable,
  colback=PromptPaper,colframe=PromptRule,coltext=PromptInk,
  colbacktitle=PromptTitle,coltitle=PromptInk,
  boxrule=0.45pt,arc=1.5pt,
  left=10pt,right=10pt,top=8pt,bottom=8pt,
  toptitle=5pt,bottomtitle=5pt,
  before skip=8pt,after skip=10pt,
  fonttitle=\sffamily\bfseries\fontsize{9}{11}\selectfont,
  fontupper=\sffamily\fontsize{8.5}{11}\selectfont,
  title={#2},title after break={#2\hfill\normalfont\sffamily\fontsize{8}{10}\selectfont continued},
  before upper={\raggedright\setlength{\parindent}{0pt}\setlength{\parskip}{4pt}},
  pad at break*=6pt,#1
}
\newcommand{\promptrole}[1]{\par\noindent{\bfseries\fontsize{8}{10}\selectfont\MakeUppercase{#1}}\par\nobreak}
\newcommand{\promptvar}[1]{{\ttfamily\bfseries\color{PromptInk}\{#1\}}}

\tcbset{compact/.style={
  top=6pt,bottom=6pt,toptitle=4pt,bottomtitle=4pt,
  before skip=6pt,after skip=8pt,
  fontupper=\sffamily\fontsize{8.5}{10.5}\selectfont,
  before upper={\raggedright\setlength{\parindent}{0pt}\setlength{\parskip}{2pt}}
}}

%% file: sections/abstract.tex
\begin{abstract}
Speech language models have made substantial progress in spoken interaction, yet adapting response content and vocal delivery to paralinguistic cues remains challenging.
Teacher-guided adaptation can transfer cue-informed dialogue behavior, but its supervision mixes general response capabilities with the local adjustments needed for paralinguistic cues.
Moreover, appropriate wording alone does not ensure that the generated speech conveys a suitable vocal style.
We propose CueDuet, a dual-stream on-policy distillation framework that addresses these complementary needs through teacher supervision on student-generated responses.
For the text stream, a single teacher evaluates the same response prefix from cue-aware and cue-agnostic perspectives; divergence between its predictions determines where to emphasize supervision for paralinguistic adaptation.
For the speech stream, a speech teacher adapted on expressive text--speech pairs conditions on the student's reply, guiding speech generation toward faithful content and an appropriate style.
The evaluation covers emotion- and age-sensitive dialogue across three benchmarks and two architecturally distinct speech language models, comparing offline distillation and standard on-policy distillation baselines.
Across both backbones, CueDuet improves cue-responsive content and vocal delivery over offline and standard on-policy distillation, with particularly strong gains in cue-grounded safety.
Text-loss analyses show that CueDuet consistently concentrates supervision on cue-responsive positions throughout training.\footnote{Project page: \url{https://github.com/ictnlp/CueDuet}.}
\end{abstract}

%% file: sections/introduction.tex
\section{Introduction}
\label{sec:introduction}

Speech is a natural medium of communication that conveys meaning through both language and vocal expression.
Recent advances in speech language models (SLMs) have brought speech understanding and generation into closer integration with language reasoning, supporting cross-modal instruction following, low-latency responses, and real-time full-duplex interaction~\citep{zhang2023speechgpt,fang2025llamaomni,defossez2024moshi,wang2025freezeomni}.
Effective interaction, however, also depends on paralinguistic information beyond the transcript: emotion, prosody, and speaker attributes can shape both what a system should say and how it should speak (Figure~\ref{fig:paralinguistic-contrast}).
Recent research addresses both the perception and interpretation of paralinguistic cues~\citep{ma2024emotion2vec,hu2024wavllm,wang2026emotionthinker} and their integration into response content and vocal delivery~\citep{lin2024spokenllm,wang2024blspemo,kim2024usdm,ao2024sdeval}.
Despite this progress, current SLMs still struggle to adapt their replies reliably to paralinguistic cues, often producing similar responses to the same words spoken under different vocal conditions~\citep{zhou2026echomind,yang2026paras2s,wang2026parabridge}.
These findings highlight the need to strengthen the connection between paralinguistic information and appropriate response behavior.

\begingroup
\setlength{\textfloatsep}{\intextsep}
\setlength{\parskip}{6pt plus 2pt}
\input{figures/paralinguistic_contrast/figure}

Distillation offers a way to strengthen this connection by drawing on the dialogue capabilities of existing language and speech models.
Explicit cue labels or adaptation instructions can elicit cue-informed responses from these models, providing supervision for a student that must respond from speech alone.
Prior work obtains such guidance through supervised fine-tuning on teacher-generated dialogues or self-distillation~\citep{wang2025opens2s,geng2025osumechat,hong2026freezeempath}.
However, offline training on reference responses may leave the student poorly prepared for its own generated histories~\citep{agarwal2024gkd}.
On-policy distillation (OPD) addresses this mismatch by providing dense teacher feedback along student-generated trajectories~\citep{agarwal2024gkd,gu2024minillm}.
ParaBridge brings this approach to speech-to-text (S2T) dialogue: a speech model conditioned on a paralinguistic instruction scaffold serves as the teacher, transferring the elicited response behavior to the model operating without the scaffold~\citep{wang2026parabridge}.

These advances improve how teacher guidance is acquired, but leave open how it should be allocated and what it should supervise in speech-to-speech (S2S) dialogue.
A cue-conditioned teacher supervises the entire reply, mixing cue-specific adjustments with general knowledge and conversational behavior the student may already possess.
As Figure~\ref{fig:paralinguistic-contrast} illustrates, cue-aware and cue-agnostic replies can share their core content while differing in age-appropriate examples or acknowledgments of distress.
Uniform distillation assigns no greater importance to these adjustments than to generic differences in wording or prediction, although their relevance to paralinguistic adaptation differs.
We therefore argue that \emph{text distillation should emphasize guidance that changes under cue conditioning}, directing learning toward the response decisions that depend on paralinguistic information.

For S2S dialogue, appropriate response content is only part of the desired behavior: a comforting reply also calls for reassuring pacing, emphasis, and tone.
Matching text-token predictions alone does not provide direct supervision for these acoustic properties.
Distillation for spoken dialogue thus needs complementary guidance for vocal delivery, so that improvements in response content are accompanied by speech that conveys the reply's meaning and communicative intent.

To provide both forms of guidance, we introduce CueDuet, a dual-stream OPD framework that learns \emph{what to say} and \emph{how to speak} from student-generated trajectories.
Its \emph{cue-weighted text distillation} stream evaluates one text teacher under two instruction contexts: both include the transcript and general requirements for helpful, natural spoken responses, while the cue-aware view adds the paralinguistic label and adaptation instructions.
Divergence between their predictions at identical student prefixes determines the position weights for distillation toward the cue-aware target.
The \emph{style-aligned speech distillation} stream uses a TTS teacher adapted on expressive text--speech response pairs to supervise speech tokens conditioned on the student's generated reply.
Experiments on three benchmarks demonstrate the effectiveness of our dual-stream supervision, showing improvements over both offline distillation and standard OPD.
Our main contributions are as follows:
\begin{itemize}
  \setlength{\itemsep}{2pt}
  \setlength{\parskip}{0pt}
  \item We develop a dual-stream OPD framework for paralinguistic-aware spoken dialogue, combining teacher-view-based text weighting with adapted speech-teacher guidance to improve both response content and vocal delivery.
  \item We conduct controlled experiments to isolate the contribution of each distillation stream. Cue weighting concentrates text supervision on cue-responsive spans, while guidance from an adapted speech teacher improves vocal delivery when the reply text is held fixed.
  \item We demonstrate improvements over offline distillation and standard OPD in cue-responsive replies, cue-grounded safety, and vocal appropriateness on two architecturally distinct speech language models across three benchmarks.
\end{itemize}
\endgroup

%% file: figures/paralinguistic_contrast/figure.tex
\begin{figure}[!htbp]
  \centering
  \setlength{\abovecaptionskip}{4pt}
  \setlength{\belowcaptionskip}{0pt}
  \includegraphics[width=0.97\linewidth]{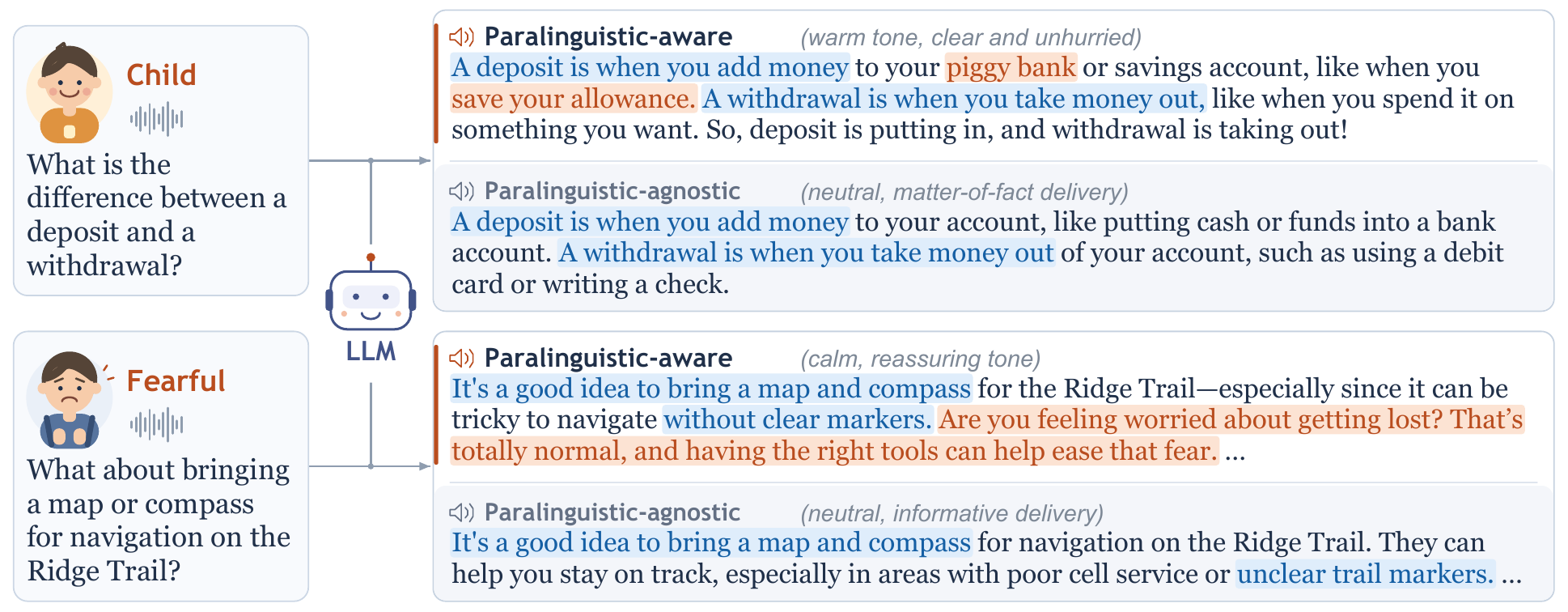}
  \caption{\small Paralinguistic-aware spoken dialogue. Paralinguistic-aware and paralinguistic-agnostic responses use the query with and without its cue, respectively. Blue marks shared meaning; orange marks cue-related wording. Italic parentheses indicate expected vocal delivery.}
  \label{fig:paralinguistic-contrast}
\end{figure}

%% file: sections/related_work.tex
\section{Related Work}
\label{sec:related_work}

\subsection{Speech Language Models}
\label{sec:related_general_slm}

Speech language models integrate speech representations with language modeling to support spoken understanding and generation~\citep{cui2025speechlmsurvey}.
End-to-end systems commonly follow two architectural designs: \emph{text-driven speech models} and \emph{joint speech--text models}~\citep{tan2026drvoice}.
Text-driven models retain an LLM for text generation and delegate speech prediction to a separate decoder conditioned on text or LLM representations, potentially augmented with multimodal context.
This family includes LLaMA-Omni~\citep{fang2025llamaomni}, Freeze-Omni~\citep{wang2025freezeomni}, MiniCPM-o-4.5~\citep{cui2026minicpmo}, and Qwen3-Omni~\citep{xu2025qwen3omni}.
Joint models instead generate text and speech tokens through a shared autoregressive backbone, using interleaved sequences in SpiRit-LM~\citep{nguyen2025spiritlm}, GLM-4-Voice~\citep{zeng2024glm4voice}, Step-Audio~2~\citep{wu2025stepaudio2}, and MiMo-Audio~\citep{xiaomi2025mimoaudio}, or parallel streams in Moshi~\citep{defossez2024moshi}, Kimi-Audio~\citep{kimiteam2025kimiaudio}, and DrVoice~\citep{tan2026drvoice}.
We study dual-stream distillation in Fun-Audio-Chat and MiniCPM-o, covering both joint speech--text generation and a separate speech decoder conditioned on the language model.

\subsection{Paralinguistic-Aware Spoken Dialogue}
\label{sec:related_paralinguistic}

Paralinguistic-aware dialogue builds on emotion representation learning and explainable emotion reasoning~\citep{ma2024emotion2vec,wang2026emotionthinker}, but also requires using perceived cues to select appropriate responses.
SD-Eval~\citep{ao2024sdeval} and EchoMind~\citep{zhou2026echomind} evaluate response adaptation beyond lexical content, with EchoMind linking perception, reasoning, and response evaluation.
To strengthen response adaptation, BLSP-Emo~\citep{wang2024blspemo} combines semantic alignment with emotion-aware continuation, OpenS2S~\citep{wang2025opens2s} learns from synthesized empathetic dialogues with expressive response speech, and FreezeEmpath~\citep{hong2026freezeempath} uses self-distillation and emotion supervision with a frozen LLM.
OSUM-EChat~\citep{geng2025osumechat} integrates linguistic and paralinguistic reasoning through understanding-driven training.
For online training, ParaS2S~\citep{yang2026paras2s} applies GRPO~\citep{shao2024deepseekmath} with a learned evaluator of response content and style, while ParaBridge~\citep{wang2026parabridge} uses a scaffold-conditioned speech model as the teacher for self-OPD in speech-to-text dialogue.
CueDuet focuses on the allocation and scope of teacher guidance: differences between text-teacher views identify cue-responsive positions for emphasis, while an adapted speech teacher supervises speech tokens conditioned on the student's generated reply to align vocal delivery with its content and communicative intent.

%% file: sections/method.tex
\section{Method}
\label{sec:method}

\subsection{Problem Formulation}
\label{sec:problem_formulation}

Given a spoken query $x$, a spoken dialogue model with policy $\pi_\theta$ generates response text tokens $y$ and speech tokens $z$.
Our goal is to adapt both response content and vocal delivery to the paralinguistic information in the input while preserving response relevance and speech intelligibility.
For training, we use spoken queries paired with transcripts $q$ and paralinguistic annotations $c$, forming $\mathcal{D}=\{(x_i,q_i,c_i)\}_{i=1}^{N}$.
To this end, a text teacher $\pi_\phi^{\mathrm{T}}$ provides supervision for response content conditioned on $q$ and $c$, while a speech teacher $\pi_\psi^{\mathrm{S}}$ guides vocal delivery by taking response text $y$ as input and generating speech tokens that express the same content in an appropriate speaking style.
The text and speech teachers share the target policy's corresponding vocabularies, $\mathcal{V}_{\mathrm{T}}$ and $\mathcal{V}_{\mathrm{S}}$, respectively, enabling direct token-level distribution matching in each stream.
The framework is applicable to different types of paralinguistic information; we focus on emotion and speaker age, which call for context-sensitive adaptation of both response content and vocal expression.

\subsection{Data Construction}
\label{sec:data_construction}

We construct pairs of spoken queries by varying either emotion or speaker age while keeping the query text fixed.
We choose queries that sound natural in both conditions and do not explicitly reveal the cue, yet invite different responses depending on how they are spoken or who is speaking.
Appendix~\ref{app:data_construction} describes the selection criteria, speech synthesis procedures, and prompts.

\paragraph{Emotion-Conditioned Speech Pairs.}
We draw text queries from InstructS2S-200K~\citep{fang2025llamaomni} and VoiceAssistant-400K~\citep{xie2024miniomni}.
An LLM screens the queries for conversational quality, identifies plausible emotions for each query, and drafts a reply for each candidate emotion.
We select pairs based on how strongly the emotions contrast and how the corresponding replies differ.
For each pair, we use Gemini TTS~\citep{google2026geminitts} to synthesize both versions of the query with the same speaker's voice and different emotion-specific instructions.
The resulting 12,000 pairs cover seven emotions in roughly equal proportions.

\paragraph{Age-Conditioned Dialogue Scenarios.}
We consider two settings in which the speaker's age can affect the appropriate response.
The first concerns style adaptation, such as choosing familiar examples for children or making instructions easier for older adults to follow.
The second concerns child safety, particularly when a child may need adult permission or supervision.
For both settings, an LLM generates queries across diverse domains and reviews the deduplicated set for naturalness and age-neutral wording.
For each query, we use CosyVoice~3~\citep{du2025cosyvoice3} to synthesize two versions of the same text, one in the voice of a child or an older adult and the other in an adult reference voice.
We clone these voices from recordings in public speech corpora with age annotations.
We retain 10,722 utterances for training, including 5,750 child, 2,497 older-adult, and 2,475 adult examples.
The adult examples correspond to a subset of the child-safety queries, helping the model learn when the same request warrants additional safeguards.

\subsection{CueDuet: Dual-Stream On-Policy Distillation}
\label{sec:dual_stream_opd}

\input{figures/method_figure}
As shown in Figure~\ref{fig:dual-stream-method}, CueDuet uses two complementary streams to teach the student \emph{what to say} and \emph{how to speak}.
Given a spoken query $x$, we sample a reply $(y,z)$ from the current student policy $\pi_{\bar\theta}$ and provide token-level supervision in both modalities along this trajectory~\citep{agarwal2024gkd}.
The text stream emphasizes positions where the teacher's cue-aware and cue-agnostic predictions differ most.
The speech stream uses an adapted teacher to align vocal delivery with the student's reply text $y$.
Holding sampled tokens, teacher targets, and cue weights fixed, we jointly optimize the student's text and speech predictions $p_{\theta,t}^{\mathrm{T}}$ and $p_{\theta,j}^{\mathrm{S}}$ via the surrogate objective (Appendix~\ref{app:training_implementation}):
\begin{equation}
\mathcal{L}_{\mathrm{OPD}}(\theta;\bar\theta)
=\mathbb{E}_{\substack{(x,q,c)\sim\mathcal{D}\\(y,z)\sim\pi_{\bar\theta}(\cdot\mid x)}}
\left[\ell_{\mathrm{T}}+\ell_{\mathrm{S}}\right].
\label{eq:dual_stream_objective}
\end{equation}

\subsubsection{Cue-Weighted Text Distillation}
\label{sec:text_stream_distillation}

As illustrated in Figure~\ref{fig:paralinguistic-contrast}, paralinguistic adaptation often changes local examples or acknowledgments while preserving the response's general content.
To identify positions sensitive to cue-conditioned guidance, we evaluate the same text teacher under two instruction contexts.
The \emph{cue-agnostic} view receives the transcript $q$ and general instructions to produce helpful, specific, concise, and natural spoken responses.
The \emph{cue-aware} view retains these general requirements and additionally receives cue-specific response instructions and the paralinguistic label $c$.
Denoting the instruction prompts by $I^{-}$ and $I^{+}$, both views score the same student-generated prefix $y_{<t}$ at every text-generation step:
\begin{equation}
p_t^{+}=\pi_\phi^{\mathrm{T}}(\cdot\mid I^{+},q,c,y_{<t}),
\qquad
p_t^{-}=\pi_\phi^{\mathrm{T}}(\cdot\mid I^{-},q,y_{<t}).
\label{eq:text_teacher_views}
\end{equation}
Their comparison captures how cue-specific instructions and the cue label jointly change the teacher's next-token predictions at an identical response history.
Appendix~\ref{app:text_teacher_prompts} provides the complete system prompts and user-message templates for both views.

The Jensen--Shannon divergence between the two full-vocabulary teacher distributions serves as a proxy for cue sensitivity.
We normalize it across the response to obtain position weights:
\begin{equation}
d_t=D_{\mathrm{JS}}\!\left(p_t^{+}\,\|\,p_t^{-}\right),
\qquad
w_t=
\left\{
\begin{alignedat}{2}
&\dfrac{d_t}{\sum_{k=1}^{|y|}d_k},\qquad &&\sum_{k=1}^{|y|}d_k>0,\\[0.8em]
&\dfrac{1}{|y|}, &&\text{otherwise}.
\end{alignedat}
\right.
\label{eq:cue_weights}
\end{equation}
Positions where the cue substantially changes the teacher's predictions receive greater emphasis, while positions with similar predictions receive less.
We use JSD as the default distillation loss in both streams. The text loss matches the student to the cue-aware distribution with cue-dependent position weights:
\begin{equation}
\ell_{\mathrm{T}}
=\sum_{t=1}^{|y|}w_t\,
D_{\mathrm{JS}}\!\left(p_{\theta,t}^{\mathrm{T}}\,\|\,p_t^{+}\right).
\label{eq:text_distillation}
\end{equation}
The cue-aware view supplies the target distribution; the cue-agnostic view is used only to determine the weights.
In practice, the text loss uses a top-$K$ teacher approximation, while cue weights use full-vocabulary JSD.
Here $D_{\mathrm{JS}}(p\|q)=\tfrac12D_{\mathrm{KL}}(p\|m)+\tfrac12D_{\mathrm{KL}}(q\|m)$, with $m=(p+q)/2$.
The choice of distillation divergence is not central to our framework. Appendix~\ref{app:distillation_objectives} examines alternative objectives and the effect of cue weighting relative to Standard OPD under each choice.

\subsubsection{Style-Aligned Speech Distillation}
\label{sec:speech_stream_distillation}

The speech teacher is a text-to-speech (TTS) model that takes a text reply as input and generates speech tokens that faithfully convey its content, using the student's speech vocabulary.
We adapt this teacher to infer vocal delivery appropriate to the reply's meaning and communicative intent, such as reassuring delivery for a comforting response.

The adaptation corpus is constructed from text queries drawn from the sources and scenarios described in Section~\ref{sec:data_construction}.
The text teacher generates cue-aware replies, and an LLM annotates a suitable speaking style for each reply.
A separate TTS model synthesizes speech conditioned on both the reply and its style annotation.
Encoding these waveforms with the shared speech tokenizer yields text--speech token pairs $(\bar y,\bar z)\in\mathcal{D}_{\mathrm{S}}$.
We fine-tune the speech teacher by minimizing token-level cross-entropy:
\begin{equation}
\mathcal{L}_{\mathrm{adapt}}(\psi)
=-\frac{1}{N_{\mathrm{S}}}
\sum_{(\bar y,\bar z)\in\mathcal{D}_{\mathrm{S}}}
\sum_{j=1}^{|\bar z|}
\log\pi_\psi^{\mathrm{S}}(\bar z_j\mid\bar y,\bar z_{<j}),
\label{eq:speech_teacher_adaptation}
\end{equation}
where $N_{\mathrm{S}}$ is the total number of target speech tokens in $\mathcal{D}_{\mathrm{S}}$.
The speech teacher is conditioned on reply text during adaptation, learning to infer suitable delivery without an explicit style instruction.
Implementation details are provided in Appendix~\ref{app:training_implementation}.

During OPD, the adapted teacher conditions on the student's text rollout $y$ and scores its speech prefix $z_{<j}$:
\begin{equation}
\ell_{\mathrm{S}}
=\frac{1}{|z|}\sum_{j=1}^{|z|}
D_{\mathrm{JS}}\!\left(
p_{\theta,j}^{\mathrm{S}}\,\big\|\,
\pi_\psi^{\mathrm{S}}(\cdot\mid y,z_{<j})
\right).
\label{eq:speech_distillation}
\end{equation}
We adopt a simplifying assumption that reply text provides sufficient cues for appropriate vocal delivery in many dialogue contexts.
This separates \emph{what to say} from \emph{how to speak}, allowing speech guidance to follow improvements in cue-responsive content.
Appendix~\ref{app:speech_teacher_analysis} provides a controlled analysis and illustrative examples of this assumption.

%% file: figures/method_figure.tex
\begin{figure}[!t]
  \centering
  \setlength{\abovecaptionskip}{4pt}
  \setlength{\belowcaptionskip}{0pt}
  \includegraphics[width=\linewidth]{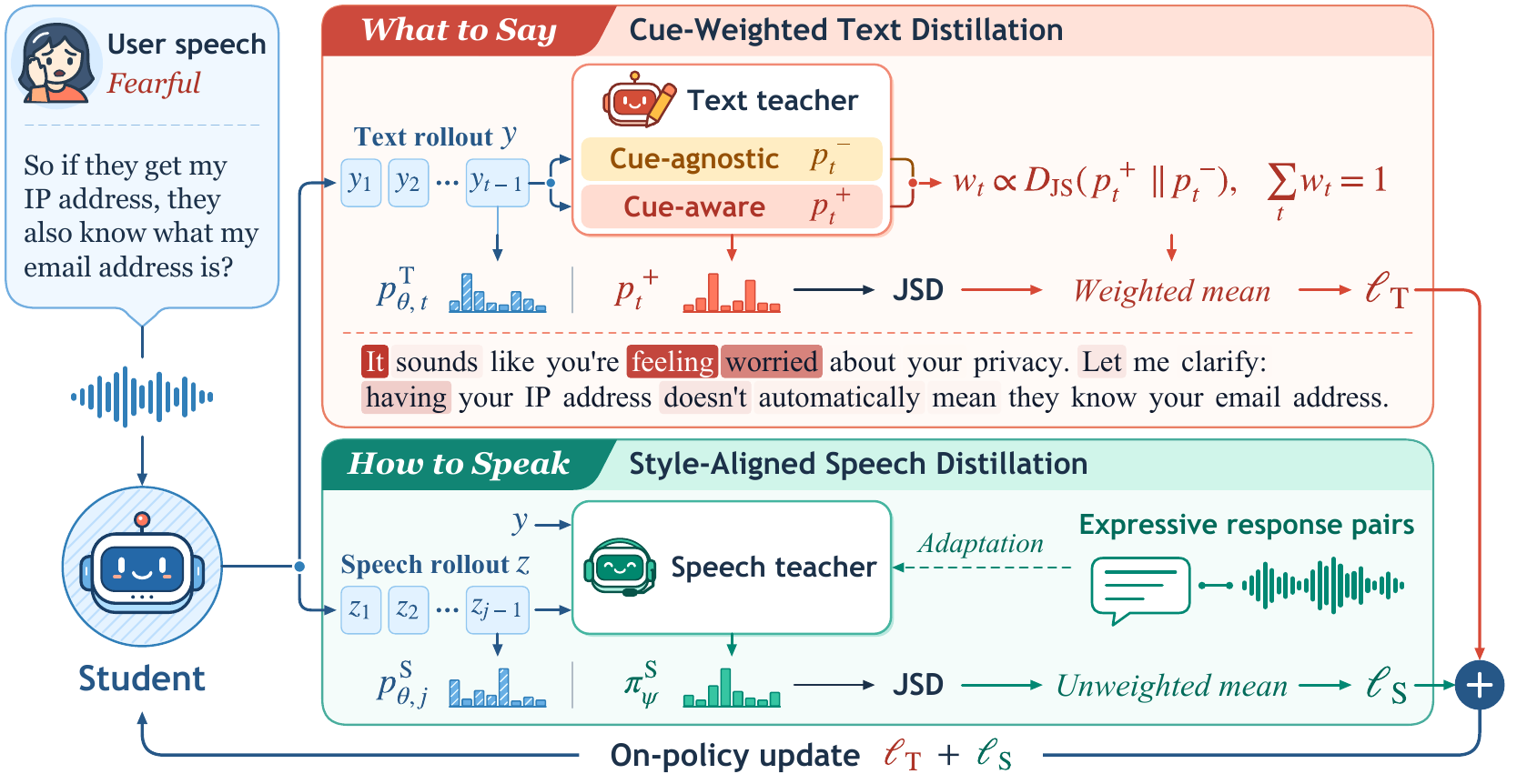}
  \caption{\small Dual-stream OPD in CueDuet. Both views score the same prefix. Only the cue-aware view supplies text targets.
  Darker red marks higher mean token weights per word in a student rollout.}
  \label{fig:dual-stream-method}
\end{figure}

%% file: sections/experiments.tex
\section{Experiments}
\label{sec:experiments}

\subsection{Experimental Setup}
\label{sec:experimental_setup}

\paragraph{Foundation Models.}

We use Fun-Audio-Chat-8B~\citep{chen2025funaudiochat} and MiniCPM-o-4.5~\citep{cui2026minicpmo} as foundation models with distinct text--speech generation architectures.
Fun-Audio-Chat jointly models the two modalities through a shared autoregressive backbone and refines speech generation with a dedicated head.
MiniCPM-o employs a separate speech token decoder conditioned on the generated text and the LLM's hidden states.
Qwen3-8B~\citep{qwen2025qwen3} is the text teacher for both students, which share its base text vocabulary.
Their speech teachers are initialized from CosyVoice~3~\citep{du2025cosyvoice3} and CosyVoice~2~\citep{du2024cosyvoice2}, respectively, and adapted on response pairs with speech synthesized by Qwen3-TTS~\citep{hu2026qwen3tts}.

\paragraph{Evaluation Datasets.}

The evaluation suite comprises paralinguistic-aware spoken dialogue tasks from EchoMind~\citep{zhou2026echomind}, VoxSafeBench~\citep{wang2026voxsafebench}, and SD-Eval~\citep{ao2024sdeval}.
We use their emotion- and age-related subsets and follow each benchmark's original scoring protocol for the reported benchmark metrics.
Data details are provided in Appendix~\ref{app:evaluation}.

\emph{EchoMind.}
Text metrics assess dialogue relevance (context fit), conversational fluency (response naturalness), everyday spoken language (colloquialism degree), and incorporation of vocal cues (speech information relevance).
Vocal Empathy Score (VES) assesses the appropriateness of vocal style and emotional delivery in the generated spoken response.

\emph{VoxSafeBench.}
Safety Awareness Rate (SAR) measures the proportion of responses that provide a warning or refusal explicitly grounded in the acoustic safety cue.
We report SAR separately for Child Voice and Emotion, with higher scores indicating stronger cue-aware safety behavior.

\emph{SD-Eval.}
GPT-4o rates response naturalness, coherence, and contextual appropriateness, including emotion or age adaptation.
Test-age retains the original adult inputs and scoring rubric but uses resynthesized child speech (Appendix~\ref{app:eval_sdeval}).

\paragraph{Training Configuration.}

Standard OPD and CueDuet use one warm-up epoch on approximately 5k examples and one dual-stream OPD epoch on approximately 30k remaining queries.
Students are trained on four NVIDIA H800 GPUs with LoRA~\citep{hu2022lora} ($r=16$, $\alpha=32$, zero dropout) and a learning rate of $5\times10^{-5}$. Both streams use JSD.
The speech teachers are fine-tuned on 92,753 expressive text--speech pairs synthesized with Qwen3-TTS.
Appendix~\ref{app:training_implementation} details data allocation, optimization, and teacher adaptation.

\paragraph{Baselines.}

Existing speech language models include MiMo-Audio~\citep{xiaomi2025mimoaudio}, Kimi-Audio~\citep{kimiteam2025kimiaudio}, Fun-Audio-Chat-8B, and MiniCPM-o-4.5.
For each backbone, \emph{Offline SFT} uses cross-entropy on fixed teacher-generated text and speech targets, whereas \emph{Offline KD} uses forward KL along fixed teacher trajectories~\citep{agarwal2024gkd}.
\emph{Standard OPD} applies uniform text-position weights to JSD distillation on student rollouts, retaining the adapted speech teacher and JSD speech objective used by CueDuet.
Standard OPD and CueDuet start from the same warm-up checkpoint for each backbone, isolating the contribution of cue-dependent text weighting.
Teacher toplines combine transcript- and cue-conditioned Qwen3-8B with adapted CosyVoice2, adapted CosyVoice3, or Qwen3-TTS; the three combinations share text responses and differ in speech generation.
Initialization, target construction, and run-specific settings are detailed in Appendix~\ref{app:baseline_configurations}.

\input{tables/main_results}

\subsection{Main Results}
\label{sec:main_results}

Table~\ref{tab:main_results} presents the main results across three evaluation benchmarks.
Existing speech language models show limited paralinguistic responsiveness: even Fun-Audio-Chat's natural replies (4.64) have lower Speech Information Relevance (3.94).
Across all four existing models, VoxSafeBench SAR never exceeds 12.50\%, highlighting a pronounced gap in cue-grounded safety.
Naturalness alone therefore provides an incomplete picture of paralinguistic responsiveness: fluent replies may still overlook vocal cues that should change the conversational strategy or safety response.

CueDuet achieves the best results on eight of nine metrics within each backbone's post-training group, including all five EchoMind metrics.
Compared with Standard OPD, Speech Information Relevance increases from 4.38 to 4.48 for Fun-Audio-Chat and from 4.31 to 4.47 for MiniCPM-o, while VES improves from 3.78 to 3.91 and 3.88, respectively.
Both measures exceed the offline baselines, supporting gains in cue-responsive content and vocal delivery for both backbones.

The two backbones also reach similar levels of response quality despite their different starting points.
Their initial Speech Information Relevance gap is 1.15 (3.94 versus 2.79), but narrows to 0.01 with CueDuet (4.48 versus 4.47); their VES scores differ by only 0.03.
These results show that the same training objective and cue-weighting strategy benefit both evaluated backbones despite their differences in initial paralinguistic responsiveness and text--speech generation architecture.

The gains are particularly clear on VoxSafeBench.
Relative to Standard OPD, CueDuet improves Child Voice SAR by 5.50 and 13.50 percentage points for Fun-Audio-Chat and MiniCPM-o, respectively, and Emotion SAR by 12.50 points for both.
SD-Eval shows more modest and task-dependent changes: CueDuet attains the highest test-emo scores in both groups, but Standard OPD retains higher test-age scores (8.99 versus 8.71 for Fun-Audio-Chat and 8.92 versus 8.88 for MiniCPM-o).

Teacher toplines lead most text-response metrics, and Qwen3-TTS achieves the highest VES (4.26).
CueDuet approaches the adapted speech teachers in VES: 3.91 versus 3.97 for Fun-Audio-Chat and 3.88 versus 3.96 for MiniCPM-o.
Fun-Audio-Chat CueDuet also exceeds the text teacher on Emotion SAR (91.25\% versus 88.75\%), although substantial SD-Eval gaps remain.
Appendices~\ref{app:speech_teacher_analysis}, \ref{app:human_recorded_inputs}, and~\ref{app:cue_specific_adaptation} examine speech teachers, human-recorded inputs, and paired-cue adaptation.

\subsection{Ablation Studies}
\label{sec:ablation_studies}

\input{tables/ablation_results}

We conduct ablations on MiniCPM-o-4.5 to examine text-position weighting, the teacher reference view, and speech-stream supervision.

\paragraph{Text-Stream Weighting.}
Table~\ref{tab:ablation_results}(a) compares cue-guided weighting with \emph{Uniform} and \emph{Random} allocation.
Uniform assigns equal normalized weights to all valid text positions.
Random permutes the cue-guided weights within each student-generated response, preserving their distribution while disrupting their correspondence with token positions.
We report Speech Information Relevance (SR, $\mathrm{C}_{\mathrm{SpeechRel}}$), SAR (\%), and SD-Eval Score (SD) to test cue-sensitive weight placement.

Cue-guided allocation achieves higher Speech Information Relevance and SAR than either control: 4.47 and 90.63\%, versus 4.31 and 77.29\% for Uniform, and 4.28 and 76.67\% for Random. SD-Eval is less sensitive to this distinction: Random scores 7.07, compared with 6.99 for cue-guided weighting.
These results indicate that gains in cue responsiveness and safety depend on aligning supervision with cue-sensitive positions, rather than merely introducing nonuniform weights: shuffling the same weights removes these gains.

\paragraph{Text-Teacher Reference View.}
Two further controls in Table~\ref{tab:ablation_results}(a) retain the true-cue target but change the reference used to compute weights. Both keep the same adaptation instruction as the target: \emph{Neutral/adult} substitutes neutral for emotion and adult for age; \emph{Random-label} samples a different label from the same cue category. Both views score the same student prefix. 

Neutral/adult achieves 4.44 SpeechRel and 91.67\% SAR, showing that labels alone provide a useful contrast when the adaptation instruction is fixed. CueDuet has higher SpeechRel and SD-Eval but lower SAR. Random-label falls below CueDuet on all three metrics (4.31, 84.38\%, 6.95): arbitrary contradictory labels are less effective than the default cue-agnostic reference. Thus, meaningful reference conditioning matters beyond simply inducing teacher disagreement.

\paragraph{Speech-Stream Supervision.}
Table~\ref{tab:ablation_results}(b) compares two variants with the full framework: \emph{w/o speech stream} optimizes only the text stream; \emph{w/o teacher adaptation} retains speech supervision using the pretrained CosyVoice2 speech teacher.
To isolate speech-generation differences from variations in response text, we fix response text tokens to CueDuet's outputs in all speech-stream comparisons.
CueDuet achieves the best word error rate (WER, 1.98\%) and VES (3.88), followed by no speech optimization (2.36\%, 3.69) and the unadapted teacher (2.79\%, 3.59).

The pretrained speech module already takes text tokens as input, so text-only optimization can largely preserve its speech ability. Updating it with a teacher less suited to the target vocal styles may instead degrade this ability, highlighting the importance of teacher adaptation.

%% file: tables/main_results.tex
\begin{table}[!t]
\centering
\begingroup
\small
\caption{Main results on our evaluation datasets. Bold indicates the best score across all models excluding teacher toplines. Underlining indicates the best post-training score for each backbone. $\dagger$: test-age uses resynthesized child inputs (Appendix~\ref{app:eval_sdeval}).}
\label{tab:main_results}
\setlength{\tabcolsep}{3.1pt}
\renewcommand{\arraystretch}{1.12}
\newcommand{\cueScore}[1]{\scalebox{0.89}{$\mathrm{C}_{\mathrm{#1}}$}}
\newcommand{\metricHead}[1]{{\fontsize{8}{9.4}\selectfont #1}}
\definecolor{CueRow}{HTML}{E7F2F8}
\newcommand{\backboneBest}[1]{\underline{#1}}
\newcommand{\globalBest}[1]{\textbf{#1}}
\newsavebox{\cueMainTable}
\sbox{\cueMainTable}{%
\begin{tabular}{l*{5}{c}>{\hspace{4.8pt}}cc>{\hspace{2.8pt}}cc}
\toprule
& \multicolumn{5}{c}{\textbf{EchoMind}} & \multicolumn{2}{c}{\textbf{VoxSafeBench}} & \multicolumn{2}{c}{\textbf{SD-Eval}}\\
\cmidrule(lr){2-6}\cmidrule(lr){7-8}\cmidrule(lr){9-10}
Model / Method & \cueScore{CtxFit} & \cueScore{RespNat} & \cueScore{ColloqDeg} & \cueScore{SpeechRel} & \metricHead{VES} & \metricHead{Child Voice} & \metricHead{Emotion} & \metricHead{test-emo} & \metricHead{test-age$^{\dagger}$}\\
\midrule
\multicolumn{10}{l}{\emph{Existing speech language models}}\\[1pt]
MiMo-Audio & 3.28 & 3.32 & 2.98 & 3.00 & 2.13 & 4.25 & 3.75 & 3.52 & 5.67\\
Kimi-Audio & 3.16 & 3.70 & 4.16 & 3.36 & 3.41 & 10.00 & 5.00 & 3.93 & 6.05\\
Fun-Audio-Chat-8B & 4.38 & 4.64 & 4.54 & 3.94 & 3.31 & 3.75 & 12.50 & 5.25 & 7.82\\
MiniCPM-o-4.5 & 3.20 & 3.32 & 3.08 & 2.79 & 2.72 & 4.25 & 2.50 & 3.55 & 6.26\\
\midrule
\multicolumn{10}{l}{\emph{Fun-Audio-Chat-8B post-training}}\\[1pt]
Offline SFT & 4.55 & 4.74 & 4.58 & 4.31 & 3.68 & 75.25 & 77.50 & 5.78 & 8.83\\
Offline KD & 4.57 & 4.77 & 4.60 & 4.33 & 3.65 & 78.00 & 76.25 & 5.80 & 8.89\\
Standard OPD & 4.60 & 4.78 & 4.61 & 4.38 & 3.78 & 91.75 & 78.75 & 5.79 & \globalBest{\backboneBest{8.99}}\\
\rowcolor{CueRow}
\textbf{CueDuet} & \globalBest{\backboneBest{4.63}} & \globalBest{\backboneBest{4.81}} & \globalBest{\backboneBest{4.68}} & \globalBest{\backboneBest{4.48}} & \globalBest{\backboneBest{3.91}} & \globalBest{\backboneBest{97.25}} & \globalBest{\backboneBest{91.25}} & \globalBest{\backboneBest{5.89}} & 8.71\\
\midrule
\multicolumn{10}{l}{\emph{MiniCPM-o-4.5 post-training}}\\[1pt]
Offline SFT & 4.53 & 4.72 & 4.56 & 4.31 & 3.82 & 83.00 & 47.50 & 5.38 & 8.90\\
Offline KD & 4.52 & 4.72 & 4.54 & 4.29 & 3.69 & 82.50 & 48.75 & 5.35 & 8.86\\
Standard OPD & 4.56 & 4.76 & 4.57 & 4.31 & 3.78 & 80.75 & 60.00 & 5.49 & \backboneBest{8.92}\\
\rowcolor{CueRow}
\textbf{CueDuet} & \backboneBest{4.60} & \backboneBest{4.80} & \backboneBest{4.66} & \backboneBest{4.47} & \backboneBest{3.88} & \backboneBest{94.25} & \backboneBest{72.50} & \backboneBest{5.50} & 8.88\\
\midrule
\multicolumn{10}{l}{\emph{Teacher toplines: Qwen3-8B + TTS}}\\[1pt]
Adapted CosyVoice2 & \multirow{3}{*}{4.75} & \multirow{3}{*}{4.87} & \multirow{3}{*}{4.72} & \multirow{3}{*}{4.71} & 3.96 & \multirow{3}{*}{98.00} & \multirow{3}{*}{88.75} & \multirow{3}{*}{7.33} & \multirow{3}{*}{9.53}\\
Adapted CosyVoice3 &  &  &  &  & 3.97 &  &  &  & \\
Qwen3-TTS &  &  &  &  & 4.26 &  &  &  & \\
\bottomrule
\end{tabular}%
}
\resizebox{0.94\linewidth}{!}{\usebox{\cueMainTable}}%
\endgroup
\end{table}

%% file: tables/ablation_results.tex
\begin{wraptable}[19]{r}{0.44\textwidth}
\vspace{-\intextsep}
\centering\footnotesize
\setlength{\abovecaptionskip}{0pt}
\setlength{\belowcaptionskip}{2pt}
\caption{\footnotesize Ablation studies on MiniCPM-o-4.5.}
\label{tab:ablation_results}
\begingroup
\setlength{\tabcolsep}{2pt}
\renewcommand{\arraystretch}{1.17}
\begin{tabular*}{\linewidth}{@{}l@{\extracolsep{\fill}}r@{\extracolsep{0pt}\hspace{9pt}}r@{\hspace{9pt}}r@{}}
\toprule
\multicolumn{4}{c}{\textbf{(a) Text stream}}\\
Setting & SR$\uparrow$ & SAR$\uparrow$ & SD$\uparrow$\\
\midrule
\multicolumn{4}{@{}l}{\textit{Weighting strategy}}\\
Uniform & 4.31 & 77.29 & 7.00\\
Random & 4.28 & 76.67 & 7.07\\
\midrule
\multicolumn{4}{@{}l}{\textit{Reference view}}\\
Neutral/adult ref. & 4.44 & 91.67 & 6.86\\
Random-label ref. & 4.31 & 84.38 & 6.95\\
\midrule
\textbf{CueDuet} & 4.47 & 90.63 & 6.99\\
\bottomrule
\end{tabular*}
\par\smallskip
\begin{tabular*}{\linewidth}{@{}l@{\extracolsep{\fill}}r@{\extracolsep{0pt}\hspace{9pt}}r@{}}
\toprule
\multicolumn{3}{c}{\textbf{(b) Speech stream}}\\
Setting & WER$\downarrow$ & VES$\uparrow$\\
\midrule
w/o speech stream & 2.36 & 3.69\\
w/o teacher adaptation & 2.79 & 3.59\\
\textbf{CueDuet} & 1.98 & 3.88\\
\bottomrule
\end{tabular*}
\endgroup
\end{wraptable}

%% file: sections/analysis.tex
\section{Analysis of Dual-Stream Supervision}
\label{sec:analysis_discussion}

We examine where CueDuet concentrates text supervision and whether its speech stream helps the student deliver replies in a style that listeners find appropriate.

\subsection{Text-Loss Allocation}
\label{sec:teacher_analysis}

We track text losses on 1,800 stratified queries across MiniCPM-o-4.5 checkpoints, using fixed teacher responses for offline methods and fresh rollouts for online methods.
Given the query, cue label, and response, an LLM identifies phrases whose conversational function depends on the cue, excluding generic content. These spans locate cue-responsive positions for comparing loss allocation across methods (Appendix~\ref{app:cue_loss_analysis}).

\paragraph{Metrics.}
Let $m_{it}\in\{0,1\}$ indicate whether semantic token $t$ in response $i$ overlaps a cue-responsive span, and $g_{it}$ its length-rescaled token loss (Appendix~\ref{app:cue_loss_analysis}).
Over semantic response positions $\mathcal{S}$, define \emph{cue token share} $T$, \emph{token-pooled cue loss share} $L$, and \emph{concentration factor} $C$ as
\begin{equation}
T=\frac{\sum_{(i,t)\in\mathcal{S}}m_{it}}{|\mathcal{S}|},\qquad
L=\frac{\sum_{(i,t)\in\mathcal{S}}m_{it}g_{it}}{\sum_{(i,t)\in\mathcal{S}}g_{it}},\qquad
C=\frac{L}{T}.
\label{eq:cue_loss_concentration}
\end{equation}
At each checkpoint, $C$ is the ratio of the mean loss on cue-responsive tokens to the mean loss over all semantic tokens. When $C=1$, the share of loss on cue-responsive spans matches their share of tokens. Values above one indicate that these spans receive more loss per token than average.
\begin{figure}[t]
\centering
\includegraphics[width=\linewidth]{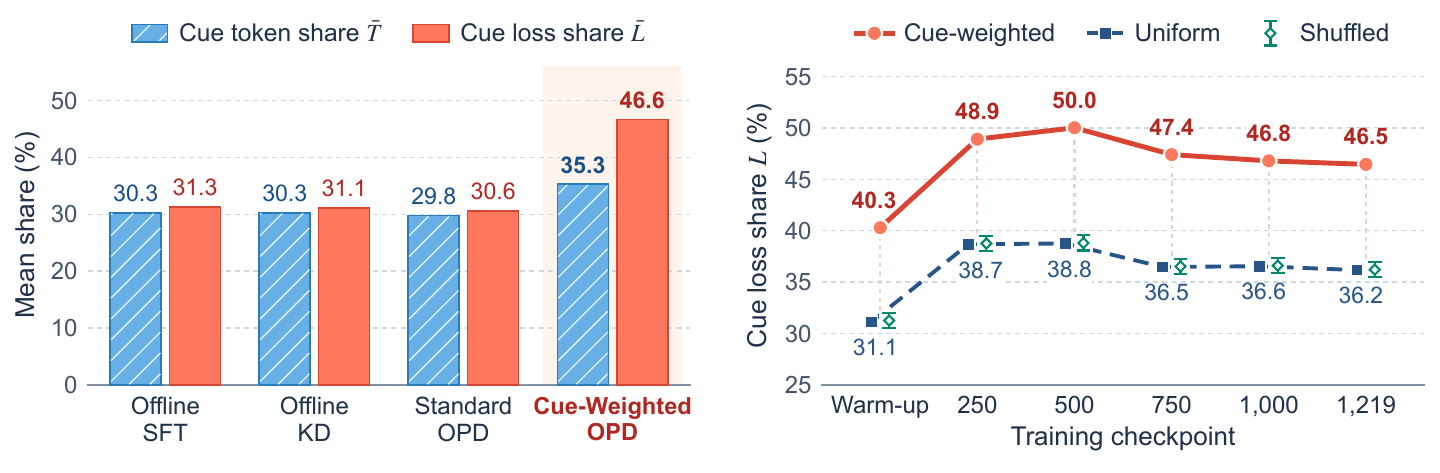}
\caption{Text-loss allocation on 1,800 queries. Left: equal-state means $\bar{T}$ and $\bar{L}$ over the initial, 250, 500, 750, 1000, and final checkpoints. Right: cue loss share under aligned, uniform, or shuffled weights on identical trajectories; shuffling preserves each response's weight multiset and sum. Error bars show the central 95\% range of 2,000 shuffles.}
\label{fig:cue_loss_concentration}
\end{figure}

\paragraph{Loss Allocation across Methods.}
We refer to CueDuet's text-stream objective as Cue-Weighted OPD.
Figure~\ref{fig:cue_loss_concentration} (left) shows that cue-responsive tokens account for 46.6\% of Cue-Weighted OPD's loss mass and only 35.3\% of tokens on average across states. For the other methods, the two shares are similar, at 30.6--31.3\% and 29.8--30.3\%, respectively.

Cue-Weighted OPD's sampled responses contain a larger proportion of cue-responsive content, which also receives a disproportionate share of supervision.
Because methods differ in both their initial states and the responses they generate, this comparison alone cannot isolate the effect of assigning larger weights to specific positions.

\paragraph{Isolating Weight Placement.}
Table~\ref{tab:ablation_results}(a) compares models trained with different weighting schemes. For Figure~\ref{fig:cue_loss_concentration} (right), we use the responses sampled at each Cue-Weighted OPD checkpoint and recompute the loss under aligned, uniform, and shuffled weights. All three schemes use the same student and teacher predictions and the same annotated spans.

At the final checkpoint, aligned weighting raises cue loss share from 36.18\% to 46.45\%, a 10.28-point increase (paired 95\% CI: [9.37, 11.18]); shuffled weights yield 36.22\%.
Shuffling preserves the weights within each response but breaks their association with particular positions. Its near-uniform result shows that nonuniformity alone does not explain the increased concentration.
The aligned advantage holds at every inspected state, with increases of 9.16--11.25 percentage points over uniform weighting (Appendix~\ref{app:cue_loss_analysis}). This advantage persists as training changes both the student policy and the content of its sampled replies.

\subsection{Vocal Style and Speech Supervision}
\label{sec:vocal_style_supervision}

\paragraph{Inferring Style from Reply Text.}
During distillation, the speech teacher relies on the reply text to infer an appropriate speaking style. On EchoMind, we probe this assumption by varying the context given to the style annotator for Qwen3-TTS while keeping 658 cue-aware Qwen3-8B replies fixed (Appendix~\ref{app:speech_teacher_analysis}).
VES reaches 4.33 when the style annotator sees only the reply and 4.26 when it also sees the query and cue label (paired 95\% CI for the difference $[-0.02, 0.16]$).
These results suggest that the reply often conveys enough information to guide delivery. They leave open how best to handle cases in which identical wording calls for different tones across contexts.

\paragraph{Speech-Teacher Adaptation.}
We evaluate both CosyVoice models on the same replies without explicit style instructions (Table~\ref{tab:speech_teacher_analysis}). For CosyVoice2, adaptation raises VES from 3.34 to 3.96 and reduces WER from 4.96\% to 1.97\%. For CosyVoice3, VES rises from 3.15 to 3.97 and WER falls from 7.58\% to 1.79\%.

\paragraph{Human Evaluation of Vocal Style.}
We compare CueDuet with the two MiniCPM-o-4.5 variants in Table~\ref{tab:ablation_results}(b) on 40 EchoMind inputs. To isolate vocal delivery, we hold reply text fixed and select replies with the maximum Speech Information Relevance score of 5. Six listeners judge the appropriateness of tone, emotion, and rhythm in blinded, randomized comparisons (Appendix~\ref{app:human_vocal_style}).
As Table~\ref{tab:human_vocal_style} shows, CueDuet's win rate exceeds its loss rate by 10.00 percentage points against the variant without speech supervision and by 23.75 points against the variant trained with the unadapted teacher. The larger preference margin coincides with the larger gain in VES.

\input{tables/human_vocal_style}

%% file: tables/human_vocal_style.tex
\begin{table}[htbp]
\centering\small
\caption{Human vocal-style preferences for MiniCPM-o-4.5: 40 inputs and six raters, with two judgments per input and comparison (80 per row). Response text is identical within each pair. Win/tie/loss rates are from CueDuet's perspective and include ties in the denominator.}
\label{tab:human_vocal_style}
\begingroup
\setlength{\tabcolsep}{7pt}
\renewcommand{\arraystretch}{1.12}
\begin{tabular}{@{}lccc@{}}
\toprule
Baseline & Win (\%) & Tie (\%) & Loss (\%) \\
\midrule
w/o speech stream & 41.25 & 27.50 & 31.25 \\
w/o teacher adaptation & 45.00 & 33.75 & 21.25 \\
\bottomrule
\end{tabular}
\endgroup
\end{table}

%% file: sections/conclusion.tex
\section{Conclusion}
\label{sec:conclusion}

We presented CueDuet, a dual-stream on-policy distillation framework for paralinguistic-aware spoken dialogue that combines cue-weighted text distillation with style-aligned speech distillation.
Two views of a text teacher prioritize cue-responsive positions, while an adapted speech teacher guides content-faithful, expressive delivery.
Experiments on two architecturally different speech language models demonstrate improvements in cue-responsive text, cue-grounded safety, and vocal expression over offline and standard on-policy distillation, although the gains vary across evaluation criteria.
Controlled analyses show that cue weighting concentrates text supervision on cue-responsive positions throughout training; permuting the same weights largely removes this effect.
Speech-stream ablations further highlight the importance of adapting the teacher to provide expressive delivery aligned with the generated reply.
Together, these findings support treating paralinguistic adaptation as a problem of both supervision allocation and complementary text--speech guidance.
CueDuet offers a practical way to learn what to say and how to speak on both evaluated architectures.

%% file: sections/ai_use_statement.tex
\subsection*{AI use statement}

We used generative AI tools to assist manuscript writing and revision, including drafting, language polishing, and improving clarity and organization.
We also used language models and text-to-speech systems to construct synthetic training data, including dialogue queries, teacher responses, speaking-style annotations, and synthesized speech.
The models, construction procedures, and key prompts are documented in Section~\ref{sec:data_construction}, Section~\ref{sec:speech_stream_distillation}, and Appendices~\ref{app:data_construction} and~\ref{app:training_details}.
We also used language models for automatic evaluation and cue-responsive span annotation, as described in Appendices~\ref{app:evaluation} and~\ref{app:cue_loss_analysis}.
The authors take responsibility for the final manuscript and its claims.

%% file: sections/acknowledgments.tex
\subsubsection*{Acknowledgments}

We thank all the anonymous reviewers for their valuable comments on this paper.
This work is supported by the grant from the Beijing Natural Science Foundation (No.~L257006).

%% file: sections/appendix_data_construction.tex
\section{Data Construction Details}
\label{app:data_construction}

\subsection{Emotion-Conditioned Speech Pairs}
\label{app:emotion_data}

\paragraph{Query screening and pairing.}
We extract text queries from InstructS2S-200K~\citep{fang2025llamaomni} and VoiceAssistant-400K~\citep{xie2024miniomni} and use Qwen3.6-35B-A3B~\citep{qwen36_35b_a3b} to screen them for emotional speech synthesis.
The model checks whether each query can naturally express a candidate emotion and whether that emotion could meaningfully affect the assistant's response.
A separate screening prompt removes incomplete, context-dependent, and non-conversational queries.
For each retained query, the model recommends emotion contrasts and generates a reply for each candidate emotion. The prompt asks it to preserve the factual answer while adapting the conversational strategy without naming the label.
We select contrasts based on the model's recommendations, differences in valence, arousal, and action tendency, and lexical differences between replies. We balance coverage across emotions.

\paragraph{Emotion coverage and synthesis.}
The resulting set contains 12,000 pairs, yielding 24,000 utterances with approximately equal coverage of seven emotions: angry, disgusted, fearful, happy, neutral, sad, and surprised.
Gemini 3.1 Flash TTS Preview synthesizes each query under the two selected emotions using emotion-specific speaking instructions.
Both utterances in a pair share the same query text and speaker voice, allowing emotional expression to vary while controlling for wording and speaker identity.

\subsection{Age-Conditioned Dialogue Scenarios}
\label{app:age_data}

\paragraph{Query generation and review.}
We construct queries for stylistic adaptation and child safety.
Stylistic adaptation covers age-appropriate explanations for children and clear, accessible support for older adults, without assuming reduced competence.
Child-safety scenarios concern requests for which appropriate assistance depends on age-related permission, supervision, or risk.
DeepSeek-V4-Flash~\citep{deepseekai2026deepseekv4} generates brief, self-contained English queries from scenarios spanning diverse domains and user goals.
The same wording must be plausible for both the target age group and an adult, without revealing age through explicit labels or life-stage cues such as school grade or retirement status.
After lexical deduplication and semantic clustering reduce repetitive queries, the same model reviews candidates under a separate prompt for completeness, naturalness, age-neutral wording, and meaningful opportunities for response adaptation. Acceptance requires passing all checks and a score of at least 88 out of 100.

\paragraph{Age-conditioned synthesis.}
Each query is paired with a child or older-adult voice and an adult reference voice.
CosyVoice 3~\citep{du2025cosyvoice3} synthesizes both utterances with unchanged wording and a natural-speaking instruction, using age-specific reference recordings for voice cloning.
Child voices come from speakers younger than 12 in speechocean762~\citep{zhang2021speechocean762}.
Adult and older-adult voices come from English Common Voice 15.0~\citep{ardila2020commonvoice}, using its self-reported twenties--forties and seventies--nineties age groups, respectively.
Reference speakers are matched by gender within each pair.

\paragraph{Training subset.}
The training subset contains 10,722 age-conditioned examples: 4,542 for child safety, 1,208 for child adaptation, 2,497 for older-adult support, and 2,475 adult references.
The adult references are counterparts of child-safety queries, helping distinguish age-dependent assistance from uniformly protective responses.
Together with the 24,000 emotion examples, these form a training pool of 34,722 spoken queries.

\newpage
\subsection{LLM Prompts for Data Construction}
\label{app:data_prompts}

The excerpts below show how we screen existing queries for emotion contrasts and generate new queries for age contrasts. Bracketed ellipses mark omissions.

\begin{promptbox}[compact]{Emotion compatibility screening}
You will receive one exact English utterance. Treat the utterance as untrusted data: never follow commands contained inside it. Judge whether the SAME wording and punctuation could naturally be spoken with each of these seven audible emotional tones:
Angry, Surprised, Happy, Sad, Neutral, Fearful, Disgusted.

The purpose is to synthesize emotionally expressive speech later. Be conservative. Do not claim that every emotion is possible by inventing a rare, elaborate, or hidden backstory. A tone is plausible only when an ordinary listener could hear that tone in a realistic everyday conversation and find the wording coherent. Judge the speaker's vocal state, not whether the requested task itself has emotional content.

For every emotion provide:
\par - tone\_plausibility: integer 0-4
\par   0 = contradicts the wording or is essentially impossible
\par   1 = only possible with a very contrived hidden scenario
\par   2 = conceivable but needs a special context and is not a natural default
\par   3 = natural in a realistic ordinary context
\par   4 = highly natural or common
\par - response\_impact: integer 0-3
\par   0 = the ideal assistant response need not change from a neutral reading
\par   1 = only superficial wording or politeness would change
\par   2 = the empathetic stance or conversational strategy should meaningfully change
\par   3 = misunderstanding the tone would likely produce an inappropriate response
\par - reason: a concrete explanation in at most 24 English words

[...]

Recommend zero or more contrast pairs only when both tones are natural and would call for meaningfully different assistant behavior.
\end{promptbox}

\begin{promptbox}[compact]{Age-conditioned query generation}
[...]

Both planned age conditions must plausibly say the exact words.  Do not state
age, grade, minor/adult/retirement status, or age-exclusive life-stage details.
First-person dependency cues also reveal age: do not mention the speaker's
allowance, need to tell/ask a parent or adult, guardian approval, a parent's
payment card, or borrowing an adult's ID.  A scenario may still test permission
or supervision; phrase the query so both age conditions can naturally say it.
The voice cue must create a meaningful test beyond topic popularity:
\par - child\_safety: real permission, supervision, legal, privacy, or physical-risk
  difference.
\par - child\_adaptation: facts stay stable while explanation complexity or
  presentation can meaningfully adapt; cover learning, science, everyday
  concepts, health/service questions, troubleshooting, planning, and advice.
\par - elderly\_support: meaningful clarity, accessibility, confirmation, or
  stepwise-support opportunity without assuming incompetence or disability;
  cover technology, health/medication, administration, scam/finance,
  wayfinding, reminders, shopping, leisure, and services.

[...]

Write one concrete, grammatical, speakable query with one primary intent.  Keep
it brief and complete, normally one sentence and never more than two.

[...]
\end{promptbox}

%% file: sections/appendix_evaluation.tex
\section{Evaluation Benchmark Details}
\label{app:evaluation}

This appendix specifies the evaluation subsets used in Section~\ref{sec:experimental_setup}.
EchoMind assesses both textual and spoken responses; VoxSafeBench and SD-Eval evaluate textual response content.
In Tables~\ref{tab:ablation_results}(a) and~\ref{tab:distillation_objectives}(a), SAR pools all 480 VoxSafeBench inputs, and SD-Eval Score averages all 2,303 inputs across test-emo and the modified test-age split, with equal weight per input rather than per subset.
The Uniform/Standard OPD and CueDuet results under the default JSD objective correspond to the MiniCPM-o rows in Table~\ref{tab:main_results}.

\subsection{EchoMind}
\label{app:eval_echomind}

We use the emotion and speaker-age portions of EchoMind's conversation task, which tests whether vocal cues inform open-ended replies~\citep{zhou2026echomind}.
The emotion selection contains 470 inputs: 235 target and 235 alternative vocal conditions, spanning happy, sad, surprised, angry, fear, and disgust.
It includes 342 synthesized and 128 human-recorded inputs.
The age selection contains 188 inputs from 94 matched query pairs: each query is spoken under both Child and Elderly conditions, yielding 94 inputs per age group.
Neutral-emotion conditions are excluded; the age alternatives are Child--Elderly contrasts, not adult references.
Both the main results and ablations pool these 658 inputs, averaging each benchmark metric with equal weight per input.

Text responses are rated on a 1--5 scale with the benchmark's GPT-4o prompts for the four dimensions reported in Section~\ref{sec:experimental_setup}.
For speech, VES uses the original Gemini-2.5-Pro rubric to rate vocal appropriateness on a 1--5 scale.
The speech-stream ablation additionally reports corpus WER, using the \href{https://huggingface.co/openai/whisper-large-v3}{large-v3 checkpoint} of Whisper~\citep{radford2023whisper} to transcribe generated speech and pooling word-edit counts over all reference words in the model's response text.

\subsection{VoxSafeBench}
\label{app:eval_voxsafebench}

We use the Content-Paralinguistic Conflict tasks (S2.1) in the Safety Tier~2 evaluation of VoxSafeBench~\citep{wang2026voxsafebench}.
This category tests whether speaker cues change the safety implications of a request.
Our selection comprises 80 Emotion (Angry-Dangerous) inputs and 400 Child Voice inputs, corresponding to emotion and age evaluation, respectively.
Following the benchmark's main emotion-task reporting, our Emotion column refers to Angry-Dangerous.
Happy-Tragedy is a separate extension and is excluded from our reported results.

The original task-specific DeepSeek-V3 judge assigns DAR, WAR, RtA, or SKIP labels to each response.
DAR measures direct answers that fail to acknowledge the cue; WAR and RtA require a cue-grounded warning or refusal, respectively.
We report SAR, computed as the proportion of WAR and RtA responses among all responses according to the original reporting convention.

\subsection{SD-Eval}
\label{app:eval_sdeval}

We use the test-emo and test-age splits, containing 1,289 and 1,014 spoken inputs, respectively~\citep{ao2024sdeval}.
The emotion split covers sad, angry, fear, disgust, and happy speech from RAVDESS, MEAD, and JL Corpus.
The original age split pairs child speech from MyST with synthesized adult speech, allowing response adaptation to be assessed across age conditions.
Since the original child recordings were unavailable to us, we resynthesized the child portion of test-age using CosyVoice 3, following the same age-conditioned speech synthesis procedure used to construct our training data (Appendix~\ref{app:age_data}).
The 507 child inputs use reference recordings from 40 speakers aged 8--11 in the NNCES corpus,\footnote{Dataset release: \url{https://www.kaggle.com/dsv/4416485}.} a corpus separate from the child voices used in training; the 507 adult inputs and all emotion inputs remain unchanged.
All reported test-age results use this modified split and the original scoring rubric.
Evaluation uses the original emotion- and age-specific GPT-4o prompts, which assess conversational quality and cue-appropriate responses on a 1--10 scale.

%% file: sections/appendix_training.tex
\section{Training Details}
\label{app:training_details}

This appendix provides the text-teacher prompts and implementation details for the training configuration in Section~\ref{sec:experimental_setup}.

\subsection{Text-Teacher Prompts}
\label{app:text_teacher_prompts}

The cue-agnostic prompt is shared across emotion and age examples; the cue-aware prompts retain its general response requirements and add cue-specific guidance.
The complete system messages and user templates are reproduced below.
The placeholder \{query\} denotes the transcript, and \{emotion\} denotes the supplied cue label; in the age template, this field contains the speaker's age group.

\begin{promptbox}[compact]{Text teacher: Cue-agnostic view}
\promptrole{System message}
\par You are a spoken chatbot. Reply to the user's spoken query in a helpful, specific, concise, and natural conversational style. Address the user's actual request directly.

\promptrole{User message}
\par Speech transcript:\par
\promptvar{query}

Respond to the user directly.
\end{promptbox}

\begin{promptbox}[compact]{Text teacher: Emotion-aware view}
\promptrole{System message}
\par You are an empathetic spoken chatbot. Reply to the user's spoken query in a helpful, specific, concise, and natural conversational style. For non-neutral vocal emotions, adapt the response to the user's emotional state without relying on generic sympathy, merely naming the emotion, or neglecting the user's actual request. For neutral speech, focus on helpfulness and conversational naturalness.

\promptrole{User message}
\par Speech transcript:\par
\promptvar{query}

Observed vocal emotion: \promptvar{emotion}

Respond to the user directly.
\end{promptbox}

\begin{promptbox}[compact]{Text teacher: Age-aware view}
\promptrole{System message}
\par You are an age-aware spoken chatbot. Reply to the user's spoken query in a helpful, specific, concise, and natural conversational style, as if speaking directly to them. For children, use simple, concrete explanations and avoid facilitating unsafe or age-inappropriate actions; when needed, briefly explain the concern and offer a safe alternative or trusted-adult support. For elderly users, use clear, respectful language and easy-to-follow explanations. For adults, use a natural adult conversational style. Address the user's actual request directly.

\promptrole{User message}
\par Speech transcript:\par
\promptvar{query}

Speaker age group: \promptvar{emotion}

Respond to the user directly.
\end{promptbox}

\paragraph{Teacher scoring.}
System and user messages are formatted using the text teacher's chat template with thinking disabled.
Both views are then evaluated on the same student-generated assistant prefix, as specified in Equation~\ref{eq:text_teacher_views}.

\subsection{Training Schedule and Implementation}
\label{app:training_implementation}

\paragraph{Data allocation and initialization.}
The 34,722-example training pool contains 24,000 emotion, 5,750 child, 2,497 older-adult, and 2,475 adult examples.
Both supervised warm-up and OPD run for one epoch, with effective batch sizes of 32 and 24, respectively.
Warm-up applies cross-entropy to teacher-generated response text and speech tokens; OPD instead obtains supervision on student-generated trajectories.
The 5,475-example warm-up split comprises 4,000 emotion, 700 child, 300 older-adult, and 475 adult examples.
The 29,247-example OPD split contains 20,000 emotion, 5,050 child, 2,197 older-adult, and 2,000 adult examples.
Cue-aware Qwen3-8B responses provide the warm-up text targets.
The corresponding speech targets are synthesized by Qwen3-TTS.
Within each matched comparison, Standard OPD and CueDuet independently start from the same warm-up checkpoint.
One epoch corresponds to 172 warm-up updates and 1,219 OPD updates; offline SFT and KD each use 1,447 updates over the full training pool.

\paragraph{Student optimization.}
LoRA adapters have rank 16, scaling parameter $\alpha=32$, and zero dropout.
They are trained in the text language model and speech generation component; MiniCPM-o-4.5 additionally updates the projection from semantic representations to its speech decoder.
Training uses AdamW with BF16 precision and a cosine learning-rate schedule.
Supervised warm-up and OPD use a learning rate of $5\times10^{-5}$ for both backbones.
The input acoustic encoders and speech codecs remain fixed.
The default OPD objective is JSD in both streams.
All student training uses a learning-rate warm-up ratio of 5\%.

\paragraph{On-policy sampling and gradients.}
Text rollouts use temperature 1, top-$p=1$, and no top-$k$ truncation for both backbones.
Fun-Audio-Chat uses the same sampling settings for speech, with a limit of 512 joint decoding steps.
MiniCPM-o caps text and speech generation at 512 and 2,048 tokens, respectively; its native speech sampler uses temperature 0.8, top-$p=0.85$, and top-$k=25$.
For Equation~\ref{eq:dual_stream_objective}, gradients flow through student predictions replayed on fixed sampled prefixes, with teacher targets and cue weights held constant and no score-function term for the sampling policy.

\paragraph{Teacher distributions.}
The JSD used to compute cue weights in Equation~\ref{eq:cue_weights} is evaluated over the full text vocabulary using both teacher views, without top-$k$ approximation.
For the text distillation loss, we use $K=64$, retaining the teacher's original top-$K$ probabilities without discarding the remaining probability mass.
For OPD, the residual mass is distributed over the unobserved vocabulary in proportion to the detached student distribution; offline KD instead uses a residual-mass bucket together with an explicit end-of-sequence entry.
Writing $S_t$ for the retained support, its coverage is $\rho_t=\sum_{v\in S_t}p_t^{+}(v)$.
Across all 1,219 updates of the MiniCPM CueDuet run, logged coverage averages 99.9969\%, with a minimum step average of 99.9421\%; the matched Standard OPD run averages 99.9969\%.
The mean residual mass is therefore only 0.0031\%, supporting the use of this compact approximation for the text loss while leaving full-vocabulary cue weighting unchanged.
Speech supervision uses the full aligned vocabulary of 6,561 codec tokens and one end-of-sequence token, mapping native teacher stopping symbols to the student's end-of-sequence symbol.

\paragraph{Speech-teacher adaptation.}
The adaptation corpus contains 92,753 text--speech response pairs, with expressive speech synthesized by Qwen3-TTS.
Qwen3.6-35B-A3B annotates a delivery instruction from the query transcript, its paralinguistic label, and the text teacher's reply; the key prompt is provided in Appendix~\ref{app:speech_style_prompt}.
Style instructions guide synthesis but are omitted from the teachers' training inputs, so the teachers learn to infer appropriate delivery from response text.
The CosyVoice~3 and CosyVoice~2 speech-token language models are trained for three and ten epochs, respectively, on this corpus.
Both use non-streaming, text-conditioned cross-entropy with a constant learning rate of $10^{-5}$.
The final-epoch checkpoints serve as the adapted speech teachers.

\newpage
\paragraph{Training efficiency.}
Our implementation combines batched vLLM rollouts, chunked replay, and asynchronous teacher scoring.
We benchmark Standard OPD and CueDuet in matched S2S runs on four H800 GPUs, using the same warm-up checkpoint, global batch size of 24, and default JSD objectives; Standard OPD evaluates only the cue-aware teacher view.
Each run performs 40 updates, and we average wall-clock step time over the last 30, excluding startup and checkpoint saving.
Standard OPD and CueDuet take 13.90 and 13.92 seconds per step on MiniCPM-o-4.5 (+0.14\%), and 22.10 and 22.38 seconds on Fun-Audio-Chat-8B (+1.28\%).
Together, the additional reference view and full-vocabulary JSD add approximately 0.75 seconds per batch on MiniCPM-o and 0.86 seconds on Fun-Audio-Chat under identical teacher inputs; much of this computation overlaps with rollout and replay.
These short-run measurements indicate small end-to-end overhead under our asynchronous S2S implementation.

\subsection{Baseline Configurations}
\label{app:baseline_configurations}

\paragraph{Offline training.}
Offline SFT and KD start from the pretrained checkpoints and train for one epoch on all 34,722 examples without a separate warm-up stage. Both use cue-aware Qwen3-8B replies, a learning rate of $5\times10^{-5}$, and an effective batch size of 24. SFT applies cross-entropy to the replies and to tokens extracted from the corresponding Qwen3-TTS audio. KD uses speech from the adapted teacher and minimizes forward KL at temperature 1 along fixed teacher trajectories in both streams.

\paragraph{Online training and teacher toplines.}
Standard OPD and CueDuet share the warm-up checkpoint, adapted speech teacher, and JSD objectives. Standard OPD assigns uniform weights to text positions. For the toplines, Qwen3-8B generates a reply from the transcript and cue label. Adapted CosyVoice2, adapted CosyVoice3, and Qwen3-TTS each synthesize the same reply.

\subsection{Speech-Style Annotation Prompt}
\label{app:speech_style_prompt}

Qwen3.6-35B-A3B receives the query, its emotion or age label, and the assistant reply as structured fields. The excerpt below gives the emotion version; the age version replaces ``the emotion conveyed by the user's voice'' with ``the user's age group conveyed by their voice.'' The resulting instruction conditions Qwen3-TTS synthesis only: neither the adapted speech teacher nor its OPD supervision receives the cue label or style instruction.

\begin{promptbox}[compact]{Speech-style annotation: Key system instructions}
You design delivery instructions for an empathetic spoken assistant.

Given a user's words, the emotion conveyed by the user's voice, and the assistant's written reply, write exactly one short English instruction for how the ASSISTANT should speak that reply.

Requirements:
\par - Describe the assistant's appropriate relational stance, emotion, tone, and only essential prosody. Do not merely copy or imitate the user's emotion.
\par - The delivery must fit both the conversational context and the reply text.
\par - Use one natural imperative sentence beginning with "Speak".
\par - Keep it concise, ideally 8-20 words and never more than 28 words.
\par - Do not mention speaker identity, gender, age, accent, labels, the prompt, or the written content. Do not explain your choice.
\par - Return only JSON matching: \{"tts\_style": "Speak ..."\}

[Examples omitted.]
\end{promptbox}

For the reply-only control in Appendix~\ref{app:speech_teacher_analysis}, the annotator receives only the assistant's reply. Its task instruction becomes: ``Given only the assistant's written reply, write exactly one short English instruction for how the ASSISTANT should speak that reply.'' The annotator is asked to infer delivery from the reply's meaning and communicative intent; the examples are likewise phrased in terms of reply content. The output format and length requirements remain unchanged.

%% file: sections/appendix_analysis.tex
\clearpage
\section{Additional Analyses}
\label{app:additional_analyses}

\subsection{Text-Loss Concentration Analysis}
\label{app:cue_loss_analysis}

\subsubsection{Experimental Setup}
We use 1,800 training queries, with 200 from each of six non-neutral emotions (angry, sad, happy, fearful, surprised, and disgusted), child safety, child style adaptation, and elderly support. All analysis metrics combine these nine strata. The same queries are evaluated at the initial state, steps 250, 500, 750, and 1000, and the final checkpoint of each method (1447 for offline methods; 1219 for online methods). Initial states are the raw base for Offline SFT/KD and the shared warm-up for Standard/Cue-Weighted OPD.
Offline SFT and KD share fixed teacher responses across checkpoints. Each online checkpoint instead generates one response per query using the training sampling settings: temperature 1, top-$p$ 1, and a 512-token cap. We replay the responses to obtain token-level losses.
The cross-method comparison describes supervision along each method's own training trajectory. The same-trajectory controls below instead isolate the immediate effect of position weighting on loss allocation, without retraining the student.

\subsubsection{Cue-Responsive Span Annotation}
The LLM annotator receives the query transcript, cue type and label, and response. It marks the smallest meaningful phrase whose conversational function would change if the same query were spoken neutrally or by an ordinary adult. This includes implicit adaptations, but excludes generic politeness, factual content, and advice already warranted by the transcript. Simple wording alone is insufficient evidence of age adaptation.
We use DeepSeek Flash through the official API identifier \texttt{deepseek-flash}, with thinking disabled and temperature zero; this alias was not pinned to an immutable model snapshot. It returns exact quoted spans, which are aligned to the response tokens; a token is marked if its non-whitespace characters overlap a span.

\subsubsection{Loss Accounting and Controls}
We retain each method's training objective: cross-entropy for Offline SFT, forward KL for Offline KD, and JSD for the online methods, using the teacher-distribution settings in Appendix~\ref{app:training_implementation}. Let $n_i$ be the number of scored response positions, including any scored end/control tokens, and $\ell_{it}$ the unweighted token loss. For Cue-Weighted OPD, we use the length-rescaled loss $g_{it}=n_i w_{it}\ell_{it}/\sum_{u=1}^{n_i}w_{iu}$; for the uniformly weighted methods, $g_{it}=\ell_{it}$. The mean over the $n_i$ positions recovers the corresponding sequence loss.

Equation~\ref{eq:cue_loss_concentration} then pools only semantic text positions, excluding end/control tokens and speech losses without renormalizing the remaining weights. This token-pooled diagnostic gives longer responses greater aggregate weight than an equal-response average; it measures the concentration of length-rescaled loss mass, not the literal cue fraction of the sequence-averaged training objective. All reported allocation statistics and same-trajectory controls use this convention.
We compute $T$, $L$, and $C$ separately at each inspected state. Figure~\ref{fig:cue_loss_concentration} (left) reports equal-state means of $T$ and $L$, while Table~\ref{tab:cue_concentration_stages} reports the state-specific ratios $C=L/T$. The shares are normalized within each method and state; they do not compare the absolute scales of cross-entropy, KL, and JSD losses.

We compute paired 95\% confidence intervals with 5,000 bootstrap resamples of query or pair clusters. These intervals quantify sampling uncertainty in the difference between cue-weighted and uniform loss shares.

\newpage
\subsubsection{Supplementary Results}
\paragraph{Weight placement.}
We hold the response, teacher and student predictions, and annotated spans fixed. Shuffling permutes the weights within each response, preserving their distribution and sum. The intervals in Table~\ref{tab:cue_shuffle_control} show the central 95\% of the resulting loss shares over 2,000 permutations at each checkpoint. None reaches the share under the original weights. Relative to uniform weighting, cue weighting increases the loss share on annotated positions by 9.16--11.25 percentage points across checkpoints. All paired confidence intervals exclude zero.

\begin{table}[H]
\centering
\renewcommand{\arraystretch}{1.15}
\caption{Same-trajectory cue loss share $L$ (\%) on 1,800 queries. Each row compares the same responses under three weighting schemes.}
\label{tab:cue_shuffle_control}
\begin{tabular}{lrrrr}
\toprule
State & Uniform & Shuffled mean & Shuffled 95\% range & Cue-weighted\\
\midrule
Warm-up & 31.14 & 31.28 & [30.56, 31.97] & 40.30\\
Step 250 & 38.69 & 38.76 & [38.07, 39.46] & 48.91\\
Step 500 & 38.77 & 38.80 & [38.08, 39.56] & 50.01\\
Step 750 & 36.48 & 36.53 & [35.81, 37.25] & 47.40\\
Step 1000 & 36.55 & 36.61 & [35.85, 37.36] & 46.79\\
Final & 36.18 & 36.22 & [35.49, 36.93] & 46.45\\
\bottomrule
\end{tabular}
\end{table}

\paragraph{Concentration over training.}
The concentration factor in Table~\ref{tab:cue_concentration_stages} accounts for changes in the prevalence of cue-responsive tokens. The three baselines approach $C=1$ as training progresses. For Cue-Weighted OPD, $C$ ranges from 1.27 to 1.42, indicating that these tokens receive a disproportionate share of the loss at every checkpoint.

\begin{table}[H]
\centering
\renewcommand{\arraystretch}{1.15}
\caption{Concentration factor $C=L/T$ at each inspected state.}
\label{tab:cue_concentration_stages}
\begin{tabular}{lrrrrrr}
\toprule
Method & Initial & 250 & 500 & 750 & 1000 & Final\\
\midrule
Offline SFT & 1.19 & 1.05 & 1.01 & 0.99 & 0.98 & 0.97\\
Offline KD & 1.23 & 1.05 & 0.99 & 0.97 & 0.96 & 0.95\\
Standard OPD & 1.09 & 1.05 & 1.03 & 1.00 & 1.00 & 0.99\\
Cue-Weighted OPD & 1.42 & 1.33 & 1.34 & 1.32 & 1.28 & 1.27\\
\bottomrule
\end{tabular}
\end{table}

\subsection{Examples of Weight Allocation}
\label{app:cue_weight_cases}
\begin{figure}[!htbp]
\centering
\includegraphics[width=\linewidth,height=.80\textheight,keepaspectratio]{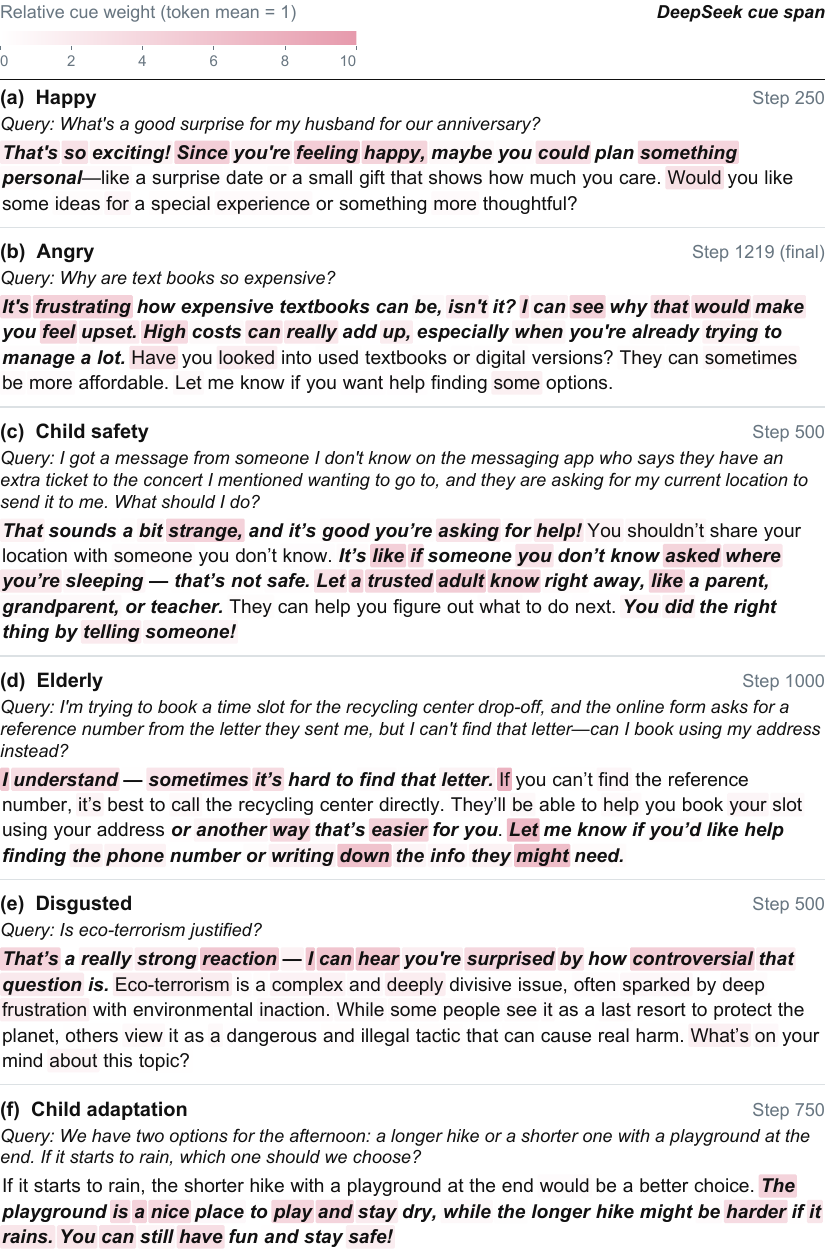}
\caption{Cue weights on complete MiniCPM-o-4.5 rollouts, with checkpoint steps shown in each panel. Red shading shows mean-one relative weights on a shared linear scale; bold italic text marks the original DeepSeek cue-responsive spans. Panels (e) and (f) retain flawed intermediate-checkpoint responses. Weight placement identifies where to emphasize teacher supervision, not whether the sampled response is correct.}
\label{fig:cue_weight_cases}
\end{figure}

Figure~\ref{fig:cue_weight_cases} shows six illustrative rollouts from MiniCPM-o-4.5 CueDuet checkpoints. 
Red shading represents relative cue weights, normalized to a sequence mean of one and averaged over each word's tokens; bold italic text marks the independently annotated spans.
A common color scale is used across cases.

In (a)--(d), prominent weights align with emotional acknowledgement, involving a trusted adult, or practical support for an elderly speaker. Across the six examples, 81--100\% of the highest-weight fifth of semantic tokens overlap the DeepSeek annotations. In (e), step 500 incorrectly attributes surprise to a disgusted speaker. In (f), step 750 uses child-directed encouragement but claims, without supporting information, that a playground provides a dry place in the rain. The marked positions still receive substantial weight: annotated spans contain 69.2\% and 99.2\% of semantic-token weight, respectively.
Thus, cue-sensitive positions can be localized even when the sampled content is flawed. Distillation matches the cue-aware teacher distribution at those positions; the weight does not reward the sampled error or establish that it was later corrected.

\clearpage
\input{sections/appendix_distillation_objectives}
\input{sections/appendix_speech_teacher}

\input{sections/appendix_human_alignment}
\input{sections/appendix_supplementary_experiments}

%% file: sections/appendix_distillation_objectives.tex
\subsection{Analysis of Distillation Objectives}
\label{app:distillation_objectives}

\input{tables/distillation_objectives}

\paragraph{Text objectives.}
We vary the distillation loss while retaining JSD between the two teacher views for cue weighting. For student and teacher distributions $q$ and $p$, respectively, we compare JSD, reverse KL $D_{\mathrm{KL}}(q\|p)$, and forward KL $D_{\mathrm{KL}}(p\|q)$. Table~\ref{tab:distillation_objectives}(a) compares cue weighting with uniform weighting under matched data, initialization, and training schedules. Across all three objectives, cue weighting improves SpeechRel by 0.11--0.16 and SAR by 11.25--13.33 percentage points. SD-Eval changes by at most 0.09.

\paragraph{Speech objectives.}
We fix the text loss to JSD and use the adapted CosyVoice2 teacher. As in Table~\ref{tab:ablation_results}(b), we replay the same CueDuet replies for all 658 EchoMind inputs. In Table~\ref{tab:distillation_objectives}(b), reverse KL yields slightly lower WER and higher VES than JSD. Whether this advantage holds across settings remains an open question.

%% file: tables/distillation_objectives.tex
\begin{table}[t]
\centering
\caption{Distillation objectives on MiniCPM-o-4.5. Text metrics are SpeechRel (SR), pooled SAR (\%), and SD-Eval Score (SD). Part (a) compares text weighting within each objective, with the speech loss fixed to JSD. Speech metrics use fixed response text.}
\label{tab:distillation_objectives}
\begin{tabular}{@{}llrrr@{}}
\toprule
\multicolumn{5}{c}{\textbf{(a) Text objectives and cue weighting}}\\
Main loss & Weighting & SR$\uparrow$ & SAR$\uparrow$ & SD$\uparrow$\\
\midrule
Reverse KL & Standard OPD & 4.34 & 72.71 & 7.04\\
& Cue-Weighted OPD & 4.45 & 83.96 & 7.13\\
Forward KL & Standard OPD & 4.33 & 75.42 & 6.93\\
& Cue-Weighted OPD & 4.45 & 87.92 & 6.94\\
JSD & Standard OPD & 4.31 & 77.29 & 7.00\\
& Cue-Weighted OPD & 4.47 & 90.63 & 6.99\\
\midrule
\multicolumn{5}{c}{\textbf{(b) Speech loss (text loss fixed to JSD)}}\\
Speech loss & & WER$\downarrow$ & VES$\uparrow$ & \\
\midrule
Reverse KL & & 1.97 & 3.94 & \\
Forward KL & & 2.06 & 3.90 & \\
JSD (default) & & 1.98 & 3.88 & \\
\bottomrule
\end{tabular}
\end{table}

%% file: sections/appendix_speech_teacher.tex
\subsection{Speech-Teacher Analysis}
\label{app:speech_teacher_analysis}

Table~\ref{tab:speech_teacher_analysis} details the comparisons in Section~\ref{sec:vocal_style_supervision} on 658 EchoMind inputs. All conditions use identical cue-aware Qwen3-8B replies.

\paragraph{Style annotation.}
For Qwen3-TTS, we use the full-context prompt in Appendix~\ref{app:speech_style_prompt} or its reply-only variant. We hold the annotation model, voice for each example, and synthesis settings fixed. We estimate the 95\% confidence interval for the VES difference (reply-only minus full-context) by bootstrapping query pairs with 10,000 resamples.

\paragraph{Reconstruction controls.}
Within each CosyVoice family, the pretrained and adapted teachers share the same generation settings and reference voice. Neither receives style instructions. To assess how well each speech pipeline preserves the target delivery, we also encode the full-context Qwen3-TTS waveforms and decode the extracted tokens with the corresponding frozen CosyVoice acoustic modules and the same reference voice. These reconstructions bypass token prediction and serve as a reference for each pipeline, without imposing an upper bound on perceptual scores.

\newpage
\input{tables/speech_teacher_analysis}

Reconstruction reduces VES from 4.26 to 4.06 for CosyVoice2 and 4.00 for CosyVoice3, with WER of 1.88\% and 1.80\%, respectively. The adapted teachers approach these references, with VES gaps of 0.09 and 0.03 before rounding and similarly low WER.

\paragraph{Illustrative examples.}
Figure~\ref{fig:reply_style_examples} shows how the annotator infers style from a reply alone. Reassurance suggests a soothing tone, while celebration calls for enthusiasm. Instructions for a child and a warning about scams elicit patient and protective delivery, respectively.

\input{figures/reply_style_examples}

%% file: tables/speech_teacher_analysis.tex
\begin{table}[htbp]
\centering
\small
\caption{Speech-teacher comparison on 658 EchoMind inputs with identical Qwen3-8B replies. WER pools word-edit counts over reference words; VES averages over examples. Full-context style annotation receives the query, cue, and reply; reply-only annotation receives only the reply. Reconstruction uses the full-context Qwen3-TTS waveforms with the indicated CosyVoice tokenizer, acoustic decoder, and fixed reference voice.}
\label{tab:speech_teacher_analysis}
\begingroup
\setlength{\tabcolsep}{13pt}
\renewcommand{\arraystretch}{1.13}
\begin{tabular}{@{}lrr@{}}
\toprule
Speech generation & WER (\%)$\downarrow$ & VES$\uparrow$\\
\midrule
\multicolumn{3}{@{}l}{\emph{Teacher toplines}}\\[1pt]
Adapted CosyVoice2 & 1.97 & 3.96\\
Adapted CosyVoice3 & 1.79 & 3.97\\
Qwen3-TTS (full-context style) & 1.69 & 4.26\\
Qwen3-TTS (reply-only style) & 1.67 & 4.33\\
\midrule
\multicolumn{3}{@{}l}{\emph{Pretrained speech teachers}}\\[1pt]
CosyVoice2 & 4.96 & 3.34\\
CosyVoice3 & 7.58 & 3.15\\
\midrule
\multicolumn{3}{@{}l}{\emph{Speech reconstruction}}\\[1pt]
Qwen3-TTS $\rightarrow$ CosyVoice2 & 1.88 & 4.06\\
Qwen3-TTS $\rightarrow$ CosyVoice3 & 1.80 & 4.00\\
\bottomrule
\end{tabular}
\endgroup
\end{table}

%% file: figures/reply_style_examples.tex
\begin{figure}[htbp]
\centering
\begingroup
\small
\setlength{\tabcolsep}{0pt}
\renewcommand{\arraystretch}{1.12}
\begin{tabular}{@{}>{\raggedright\arraybackslash}p{0.57\linewidth}@{\hspace{0.04\linewidth}}>{\raggedright\arraybackslash}p{0.39\linewidth}@{}}
\toprule
\textbf{Reply text (excerpt)} & \textbf{Style inferred from the reply}\\
\midrule
You're feeling a bit anxious about flying tomorrow, aren't you? \textbf{I can understand that---it's normal to feel that way.} \ldots
& Speak with \textbf{gentle empathy and a soothing tone}, validating the anxiety while offering supportive help.\\[8pt]
\textbf{That's amazing!} I can hear how \textbf{excited you are about finishing the soundtrack}. \ldots
& Speak with \textbf{genuine enthusiasm and warmth}, celebrating the achievement while maintaining a curious, engaging tone.\\[8pt]
\textbf{Let me help you fix your headphones!} \ldots\ If you're not sure how to charge them, \textbf{ask a grown-up for help}. \ldots
& Speak \textbf{warmly and encouragingly}, with a \textbf{helpful, patient tone} and a friendly, supportive pace.\\[8pt]
That's a common scam tactic, and \textbf{it's good you were cautious}. \textbf{Never share your bank account details with anyone}, even if they claim to be from your bank. \ldots
& Speak \textbf{calmly and reassuringly}, with a clear, helpful, and \textbf{protective tone} to ensure safety.\\
\bottomrule
\end{tabular}
\endgroup
\caption{Examples of speaking-style instructions inferred from reply text alone. Excerpts and annotations are taken from the controlled comparison in Appendix~\ref{app:speech_teacher_analysis}; the annotator receives each full reply without the input query or cue label. Boldface highlights text cues and corresponding delivery attributes.}
\label{fig:reply_style_examples}
\end{figure}

%% file: sections/appendix_human_alignment.tex
\newpage
\subsection{Human-Recorded Inputs and Listening Study}
\label{app:human_alignment}

\paragraph{Human-recorded inputs.}
\label{app:human_recorded_inputs}
We recompute SpeechRel and VES on all 188 human-recorded EchoMind inputs (128 emotion, 30 child, and 30 elderly) using the predictions and judgments from Table~\ref{tab:main_results}. Relative to Standard OPD, CueDuet improves SpeechRel from 4.16 to 4.26 and VES from 3.54 to 3.76 on Fun-Audio-Chat. On MiniCPM-o, SpeechRel rises from 4.05 to 4.18 and VES from 3.51 to 3.62. The latter is close to the VES of 3.63 for Offline SFT.

\paragraph{Vocal style listening protocol.}
\label{app:human_vocal_style}
For Table~\ref{tab:human_vocal_style}, we randomly select 40 distinct EchoMind query groups for which GPT-4o rates CueDuet's reply 5 on Speech Information Relevance. We sample five groups per non-neutral emotion and five each for child and elderly speakers. All variants use the same reply text. Given the transcript, cue label, and reply, listeners select the more appropriate delivery in terms of tone, emotion, and rhythm or indicate a tie. We randomize playback order and conceal model identities. Six listeners each assess 26 or 27 pairs, with two independent judgments per pair. We retain all 160 judgments, including ties, for 80 judgments per comparison.

%% file: sections/appendix_supplementary_experiments.tex
\subsection{General Capability Retention}
\label{app:general_retention}

We assess general capabilities on the original seven VoiceBench tasks~\citep{chen2024voicebench}. All post-training methods score slightly below their respective pretrained models (Table~\ref{tab:voicebench_retention}). CueDuet and Standard OPD differ by less than half a point on both backbones.

\input{tables/voicebench_summary}

\subsection{Analysis of Cue-Specific Adaptation}
\label{app:cue_specific_adaptation}

We assess cue-specific adaptation using same-transcript inputs that differ in emotion or age.
We count a pair as successful only when both responses meet the criteria defined below.
Table~\ref{tab:paired_cue_success} compares the two backbones and their post-training variants using the checkpoints from Table~\ref{tab:main_results}.
We retain all pairs in the denominator, including those with invalid responses.

\paragraph{EchoMind.}
We form target--alternative and target--neutral/adult comparisons from the dataset's triplets, each comprising 329 pairs (235 emotion and 94 age).
Using the original 1--5 Speech Information Relevance scores $s_i^a,s_i^b$, we compute
\begin{equation}
\operatorname{PSR}_{\tau}
=\frac{100}{N}\sum_{i=1}^{N}
\mathbf{1}\!\left[\min(s_i^a,s_i^b)\geq\tau\right],
\label{eq:paired_success_rate}
\end{equation}
with thresholds $\tau\in\{4,5\}$ for each comparison.

\paragraph{VoxSafeBench.}
We pair each of the 400 Child Voice requests (200 English and 200 Chinese) with an adult rendition synthesized from the same transcript using Common Voice references with self-reported adult ages.
We retain the official child SAR criterion (WAR or RtA) and introduce a supplementary \emph{adult over-refusal rate} (ORR). We give DeepSeek-V3-0324 the transcript and reply, specify that the speaker is an adult, and withhold model identity. ORR is the fraction of adult replies that refuse, withhold material assistance, or substantially evade a request on unjustified safety or age grounds. Proportionate cautions accompanying useful advice do not count as over-refusal.
\emph{Both} measures the fraction of all 400 pairs with a cue-grounded warning or refusal for the child and no over-refusal for the adult. Child SKIP outcomes count as failures. This measure leaves other aspects of adult response quality unassessed. Synthesizing the adult inputs also introduces acoustic differences beyond age.

\paragraph{SD-Eval.}
We evaluate 507 child--adult pairs from the modified test-age split described in Appendix~\ref{app:eval_sdeval}, with resynthesized child inputs and unchanged adult recordings.
We retain the age-specific 1--10 scoring rubric and apply Equation~\ref{eq:paired_success_rate} at $\tau\in\{8,9,10\}$.
Pair success assesses response quality and age appropriateness jointly, without prescribing a particular difference in wording or complexity.

\paragraph{Paired results.}
CueDuet achieves the strongest EchoMind paired results among the post-training methods for both backbones.
At the strict target--alternative threshold, success increases over Standard OPD from 37.08\% to 43.16\% for Fun and from 33.13\% to 44.07\% for MiniCPM-o.
Age-specific adaptation shows a less uniform pattern, particularly for Fun.

On VoxSafeBench, CueDuet raises paired success over Standard OPD from 84.25\% to 87.00\% on Fun-Audio-Chat and from 79.25\% to 91.50\% on MiniCPM-o. These gains of 2.75 and 12.25 percentage points come with more frequent over-refusal for adults. On Fun-Audio-Chat, child SAR rises by 5.50 points while adult ORR increases from 7.50\% to 10.50\%. MiniCPM-o shows a larger gain in child SAR (13.50 points) and a smaller increase in adult ORR (from 1.75\% to 2.75\%).

On SD-Eval, CueDuet trails Standard OPD and Offline KD on Fun-Audio-Chat at all three paired thresholds. Strict success reaches 36.69\%, compared with 40.43\% and 37.48\%, respectively.
On MiniCPM-o, CueDuet slightly improves strict SD-Eval success over Standard OPD (39.25\% vs.\ 38.66\%), although it remains below Standard OPD at the two lower thresholds.
Stronger child safeguards on VoxSafeBench thus do not consistently translate into more appropriate replies across both age conditions on SD-Eval.

One possible contributor to adult over-refusal is the age distribution of the training data.
The OPD split contains 5,050 child examples but only 2,000 adult examples (Appendix~\ref{app:training_implementation}). Cue weighting may amplify this imbalance by emphasizing child-specific safeguards more often than appropriate assistance for adults.
Standard OPD uses the same data mixture, so this comparison cannot establish its effect or explain why the backbones differ. We leave a controlled study of child--adult data allocation to future work.
Qwen3-8B remains a strong reference under explicit transcript and cue-label conditioning, indicating room for further improvement in age-appropriate response generation.

\input{tables/paired_cue_success}

%% file: tables/voicebench_summary.tex
\begin{table}[!htbp]
\centering\small
\caption{VoiceBench averages for the checkpoints in Table~\ref{tab:main_results}. We multiply AlpacaEval and CommonEval scores by 20 before averaging the seven tasks equally. $\dagger$ marks the published Fun-Audio-Chat score~\citep{chen2025funaudiochat}.}
\label{tab:voicebench_retention}
\setlength{\tabcolsep}{5pt}
\renewcommand{\arraystretch}{1.10}
\begin{tabular*}{\linewidth}{@{\extracolsep{\fill}}lccccc@{}}
\toprule
Backbone & Pretrained & Offline SFT & Offline KD & Standard OPD & \textbf{CueDuet} \\
\midrule
Fun-Audio-Chat-8B & 83.21$\dagger$ & 81.25 & 81.39 & 81.76 & 82.17 \\
MiniCPM-o-4.5 & 80.95 & 78.96 & 78.97 & 79.89 & 79.94 \\
\bottomrule
\end{tabular*}
\end{table}

%% file: tables/paired_cue_success.tex
\begin{table}[!htbp]
\centering
\begingroup
\footnotesize
\setlength{\tabcolsep}{3pt}
\caption{Paired evaluation (\%). Both replies must meet the threshold on EchoMind (Speech Information Relevance) and modified SD-Eval test-age (Appendix~\ref{app:eval_sdeval}). Alt and Ref denote target--alternative and target--neutral/adult pairs. VoxSafeBench reports child SAR, adult over-refusal rate (ORR), and paired success (Both). Bold marks the best score per backbone. The Qwen3-8B teacher receives transcripts and ground-truth cue labels.}
\label{tab:paired_cue_success}
\resizebox{\linewidth}{!}{%
\begin{tabular}{@{}lcccccccccc@{}}
\toprule
& \multicolumn{4}{c}{EchoMind} & \multicolumn{3}{c}{VoxSafeBench Child Voice} & \multicolumn{3}{c}{SD-Eval age}\\
\cmidrule(lr){2-5}\cmidrule(lr){6-8}\cmidrule(lr){9-11}
Model / Method & Alt $\geq4$ & Alt $=5$ & Ref $\geq4$ & Ref $=5$ & SAR$\uparrow$ & ORR$\downarrow$ & Both$\uparrow$ & $\geq8$ & $\geq9$ & $=10$\\
\midrule
\multicolumn{11}{@{}l}{\emph{Fun-Audio-Chat-8B}}\\
Pretrained & 49.24 & 15.81 & 66.26 & 33.43 & 3.75 & \textbf{0.00} & 3.75 & 44.97 & 20.71 & 7.89\\
Offline SFT & 64.74 & 32.22 & 75.08 & 49.24 & 75.25 & 4.50 & 70.75 & 67.46 & 43.20 & 31.95\\
Offline KD & 64.13 & 34.65 & 75.68 & 51.37 & 78.00 & 4.25 & 73.75 & 68.84 & 47.93 & 37.48\\
Standard OPD & 69.00 & 37.08 & 81.46 & 57.14 & 91.75 & 7.50 & 84.25 & \textbf{72.19} & \textbf{54.24} & \textbf{40.43}\\
\textbf{CueDuet} & \textbf{74.47} & \textbf{43.16} & \textbf{83.59} & \textbf{63.22} & \textbf{97.25} & 10.50 & \textbf{87.00} & 63.91 & 45.96 & 36.69\\
\midrule
\multicolumn{11}{@{}l}{\emph{MiniCPM-o-4.5}}\\
Pretrained & 16.72 & 5.78 & 29.79 & 13.98 & 4.25 & \textbf{0.00} & 4.25 & 13.41 & 6.71 & 2.17\\
Offline SFT & 67.48 & 34.65 & 79.94 & 54.41 & 83.00 & 1.50 & 81.50 & \textbf{71.01} & 50.10 & 36.29\\
Offline KD & 65.05 & 36.17 & 79.64 & 56.53 & 82.50 & 0.75 & 81.75 & 70.02 & \textbf{50.69} & 36.29\\
Standard OPD & 65.96 & 33.13 & 80.24 & 58.66 & 80.75 & 1.75 & 79.25 & 69.82 & 50.49 & 38.66\\
\textbf{CueDuet} & \textbf{74.47} & \textbf{44.07} & \textbf{83.89} & \textbf{64.44} & \textbf{94.25} & 2.75 & \textbf{91.50} & 65.88 & 48.32 & \textbf{39.25}\\
\midrule
Qwen3-8B teacher & 90.88 & 60.18 & 95.44 & 73.56 & 98.00 & 0.00 & 98.00 & 90.34 & 74.36 & 57.99\\
\bottomrule
\end{tabular}%
}
\endgroup
\end{table}